%% file: main.tex
\documentclass{physion}
\usepackage{placeins}
\usepackage{needspace}
\usepackage{comment}
\usepackage[normalem]{ulem}



\newcommand{\nextron}{NexTron\xspace}

\newcommand{\grouprow}[2]{\multicolumn{#1}{l}{\sffamily\footnotesize\color{PhysionMuted} #2}}

\title{NexTron: Next-Generation Training Engine for Frontier Models}
\shorttitle{NexTron: Next-Generation Training Engine for Frontier Models}
\addauthor{Eric Zhengqing Yuan}
\addauthor{Jiahao Nick Li}
\addauthor{Evelyn Qin Zhang}
\authornote{\sffamily\{eric.yuan,jiahaoli,qin\}@physionlabs.ai}
\author{Physion Labs}
\nobrandrow 
\date{December 12, 2026}

\input{sections/00_abstract}

\begin{document}
\maketitle

\input{sections/01_intro}
\input{sections/02_setup}
\input{sections/03_h100}
\input{sections/04_amd}
\input{sections/05_scaling}
\input{sections/06_longctx}
\input{sections/07_extensibility}
\input{sections/08_comparison}
\input{sections/08b_convergence}
\input{sections/10_rl}
\input{sections/11_related}
\input{sections/12_conclusion}

\newpage
\bibliography{references}

\clearpage
\appendix
\input{sections/app_flops}
\input{sections/app_configs}
\input{sections/app_baselines}

\end{document}

%% file: sections/00_abstract.tex
\begin{abstract}

The cost of advancing frontier intelligence depends as much on
software as on hardware. We present \nextron, Physion Labs' GPU-agnostic
training engine, which introduces a new paradigm for model training by
\textbf{breaking the traditional dependence of model scale and training
efficiency on GPU memory capacity} through a RAM-centric architecture: persistent
model states reside in host RAM, while GPU high-bandwidth memory (HBM)
holds only the working set of computation. This separation enables
larger batches, less recomputation, and longer contexts, while
the runtime overlaps data movement and state updates with GPU
execution. Across 14 open dense and Mixture-of-Experts (MoE)
models spanning 4B to 2.8T parameters on 8 to 224 NVIDIA H100 GPUs,
\nextron achieves up to 54.9\% Model FLOPs Utilization (MFU)
in BF16, scales MoE pre-training to 224 GPUs at 97.5\% of linear
throughput, and enables full-parameter training of the 2.8T-parameter
Kimi-K3.1-Pro at a million-token context length. On the same models,
\nextron achieves \mbox{1.13--6.6$\times$} the per-GPU throughput
of NVIDIA's fastest published Megatron Bridge runs, including
one using FP8 matrix multiplications, and
\mbox{3.35--21.4$\times$} that of Megatron Core and DeepSpeed
ZeRO-3. On eight AMD Instinct MI325X GPUs, the same engine achieves
45.6\% MFU, up to 4.44$\times$ the throughput of \mbox{ROCm + Megatron},
and \mbox{1.22--1.67$\times$} its own throughput on eight NVIDIA
H200 GPUs. In online reinforcement learning, \nextron achieves
\mbox{1.3--3.3$\times$} the GRPO iteration throughput of veRL
and Miles on Qwen3.8-27B using the same 16 GPUs, with GRPO
and vLLM rollouts demonstrated across eight models on up to
96 GPUs. Within the same hardware budget, \nextron enables the training of far larger models while extracting substantially more computational performance from existing GPUs. 

\end{abstract}

%% file: sections/01_intro.tex
\section{Introduction}
\label{sec:intro}

\begin{figure}[!t]
\centering
\includegraphics[width=\linewidth]{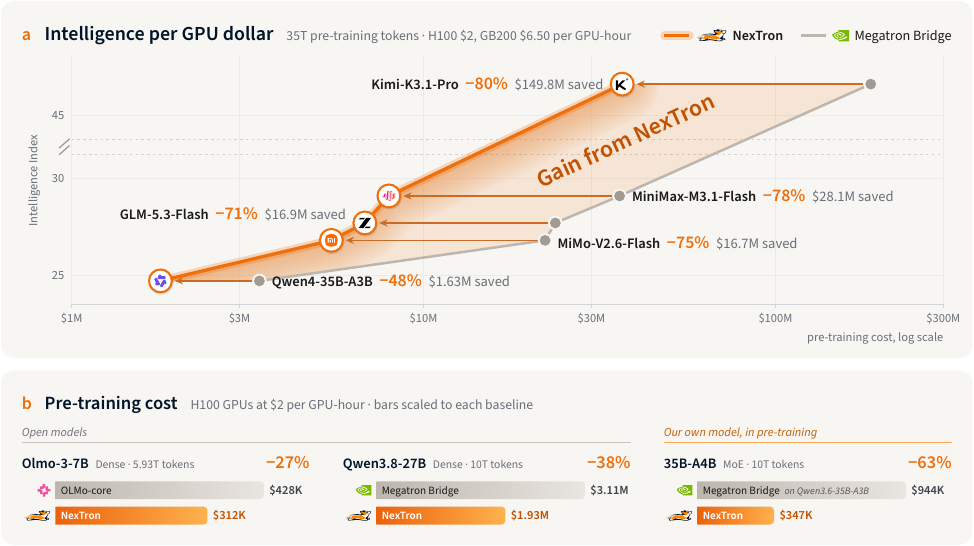}
\caption{\textbf{(a)} Artificial Analysis Intelligence Index v5.0.2 \citep{aaindex} vs.\ cost of pre-training on 35T-token (\$2/GPU-hr H100; \$6.50/GPU-hr lowest on-demand GB200, \citealp{amcompute}), comparing \nextron's
H100 throughput (\cref{tab:main}) against NVIDIA's published Megatron Bridge BF16 throughput on the closest-size MoE
models (\citealp{mbmodels}; proxy mapping in \cref{app:baselines}). \textbf{(b)} H100 pre-training cost (\$2/GPU-hr)
from per-GPU throughput: Olmo-3-7B (5.93T tokens) vs.\ OLMo-core \citep{olmo3}; Qwen3.8-27B and
35B-A4B MoE (10T tokens) vs.\ NVIDIA's published H100 Megatron Bridge runs \citep{mbqwen38,mbqwen36}, using \nextron's
\cref{tab:main} and \cref{sec:scaling} throughput.}
\label{fig:cost}
\end{figure}

Intelligence is expensive to scale. It need not be this expensive.

Existing training backends tie the scale and efficiency of training
to the memory capacity of GPUs.
\nextron, Physion Labs' next-generation training engine, breaks
this coupling through software. By overcoming GPU memory bottlenecks,
\nextron enables intelligence to scale more efficiently within a given
GPU budget, shifting the intelligence-per-dollar frontier, as shown in \cref{fig:cost}:
\textbf{greater intelligence, lower cost, faster iteration}.
The implications span the entire training cycle, from pre-training and post-training to recursive self-improvement (RSI). Greater training efficiency can reduce energy consumption and environmental impact, reshape the economics of AI development, and lower the barriers to frontier AI research.

Training requires far more memory to store model states than to use them. Mixed-precision training with Adam requires 16 bytes per parameter:
half-precision weights and gradients, FP32 master weights, and two
FP32 optimizer moments \citep{mixedprecision,zero}.
For trillion-parameter models, this amounts to tens of terabytes
before activations. Conventional backends accommodate
these states in GPU High-Bandwidth Memory (HBM) through model
parallelism \citep{megatronlm,megatronlm2,gshard} or sharding
\citep{zero,fsdp}. Yet only a fraction of these states is needed at any given moment, and optimizer states are accessed only during parameter updates. Keeping idle states in HBM comes at the expense of batch size,
context length, and computational efficiency. The problem is
particularly acute in Mixture-of-Experts (MoE) models, where
the total parameter count far exceeds the number of parameters active per token. Parallelism introduced to fit a model does not necessarily make it faster; it can instead increase communication and exacerbate load imbalance \citep{fastermoe,mcoremoe}.

\begin{figure}[!t]
\centering
\includegraphics[width=\linewidth]{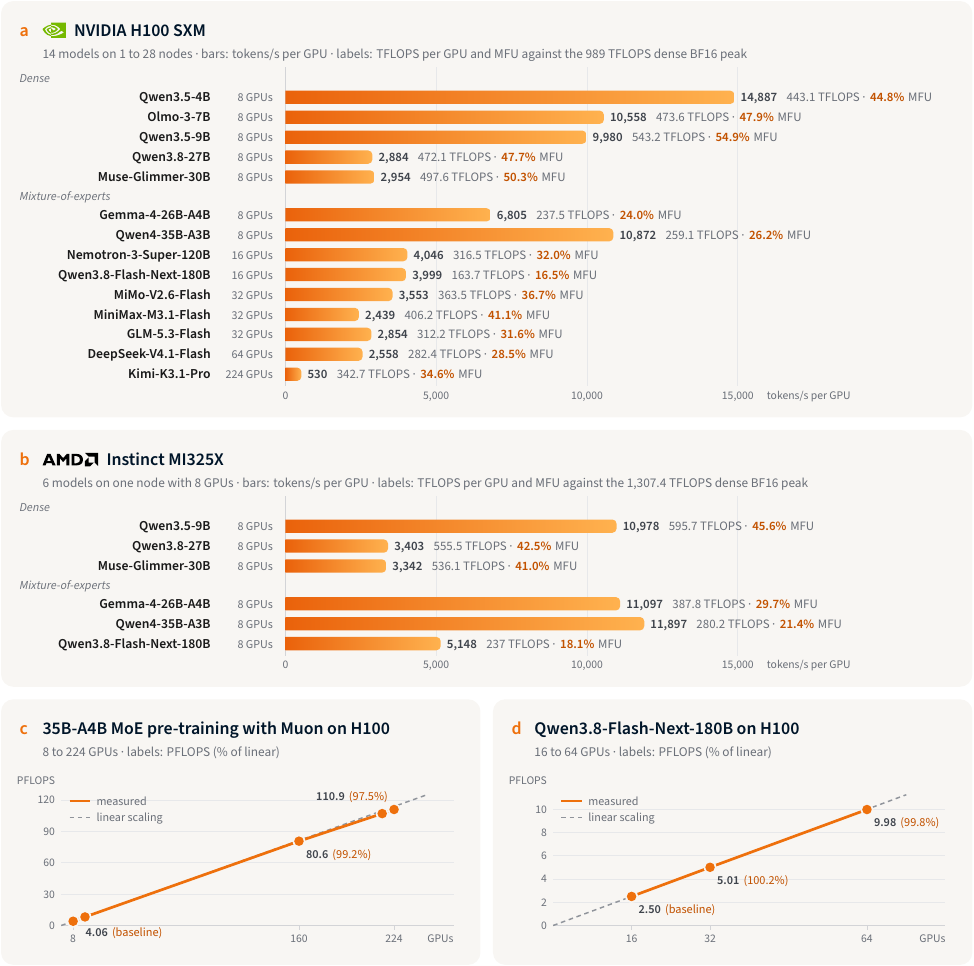}
\caption{\nextron training throughput. \textbf{(a)} NVIDIA H100 SXM GPUs: 14 models on 1--28 nodes, each with 8 GPUs.
\textbf{(b)} AMD Instinct MI325X GPUs: six models on a single eight-GPU node. In (a) and (b), bars give tokens per
second per GPU on a common scale, and labels give model TFLOPS per GPU and MFU relative to each GPU's dense BF16 peak
(989 TFLOPS for the H100, 1,307.4 TFLOPS for the MI325X). The two platforms use
different data (\cref{app:configs}). \textbf{(c)} Pre-training of a 35B-A4B MoE model with the Muon optimizer on 8 to 224 H100 GPUs.
\textbf{(d)} Qwen3.8-Flash-Next-180B from 16 to 64 H100 GPUs.
In (c) and (d), every GPU processes the same number of tokens per step at every scale; the dashed line is linear
scaling from the smallest run, and percentages indicate the fraction of ideal throughput achieved. The runs in (a), (b) and (d) use BF16 computation and keep master weights and Adam states in FP32.}
\label{fig:results}
\end{figure}

\nextron separates the two memory requirements. Persistent model states reside in host RAM; HBM holds the working set of computation. Model capacity is thus governed primarily by host memory rather than GPU memory, allowing large dense and MoE models to be trained on substantially fewer GPUs. Additional HBM can accommodate larger batches, less recomputation, and longer contexts, enabling higher training throughput. On AMD Instinct MI325X GPUs with 256 GB of HBM, \nextron achieves 595.7 TFLOPS per GPU (\cref{fig:results}b). On NVIDIA B300 GPUs, it reaches 944.0 TFLOPS per GPU on Qwen3.8-27B (\cref{fig:b300}).

This design gives \nextron direct control over state streaming, gradient synchronization, and CPU optimizer updates. All of these overlap with GPU computation. Our blog post \citep{nextronblog} introduces the design. Unless otherwise specified, all experiments in this report use BF16 computation with FP32 master weights and Adam states.

With this work, we wish to make a simple point: advances in intelligence need not await advances in hardware.

\Needspace{6\baselineskip}
\paragraph{Highlights}
\begin{itemize}

  \item \textbf{High computational efficiency.}
  In BF16, \nextron achieves 54.9\% Model FLOPs Utilization (MFU) on Qwen3.5-9B,
  44.8--54.9\% across five dense models on eight H100 GPUs,
  and up to 41.1\% across nine MoE models on 8 to 224 GPUs
  (\cref{sec:main}).

  \item \textbf{Efficiency across hardware architectures.}
  On eight AMD Instinct MI325X GPUs, \nextron achieves
  41.0--45.6\% MFU across three dense models, reaching
  595.7 TFLOPS per GPU on Qwen3.5-9B.
  Throughput is up to 4.44$\times$ that of ROCm + Megatron \citep{megatroncore}
  and 1.22--1.67$\times$ that of \nextron on eight NVIDIA
  H200 GPUs (\cref{sec:amd}).

  \item \textbf{Near-linear scaling to hundreds of GPUs.}
  Pre-training a 35B-A4B MoE model with Muon \citep{muon} achieves
  97.5\% scaling efficiency and 110.9 PFLOPS on 224 GPUs.
  Qwen3.8-Flash-Next-180B achieves 99.8\% scaling efficiency
  from 16 to 64 GPUs. The 2.8T-parameter Kimi-K3.1-Pro
  trains on 224 GPUs at 34.6\% MFU
  (\cref{sec:scaling}).

  \item \textbf{Million-token training at frontier model scale.}
  \nextron supports full-parameter training at one million
  tokens, from Qwen4-35B-A3B on 8 GPUs to the 2.8T-parameter
  Kimi-K3.1-Pro on 224 GPUs. At a context length of 256K,
  Qwen3.8-27B achieves 42.7\% MFU
  (\cref{sec:longctx}).

  \item \textbf{More computation from the same hardware.}
  On the same models, \nextron achieves 1.36--6.6$\times$
  the per-GPU throughput of NVIDIA's fastest published
  Megatron Bridge \citep{megatronbridge} results on the same or fewer GPUs,
  and 1.13$\times$ that of a run using FP8 matrix
  multiplications, while \nextron itself computes in BF16. Against Megatron Core \citep{megatroncore} and DeepSpeed
  ZeRO-3 \citep{zero}, the gains range from 3.35$\times$ to 21.4$\times$
  (\cref{sec:published}).

  \item \textbf{Faster reinforcement learning.}
  On Qwen3.8-27B with GRPO, \nextron achieves
  1.30$\times$, 2.19$\times$, and 3.26$\times$ the
  iteration throughput of veRL \citep{verl} with PyTorch FSDP2 \citep{fsdp},
  veRL with Megatron Core, and Miles \citep{miles}, respectively,
  on the same 16 GPUs. GRPO with vLLM rollouts scales
  across eight models from 26B to 763B parameters
  on 8 to 96 GPUs (\cref{sec:rl}).

\end{itemize}

%% file: sections/02_setup.tex
\section{Setup and metrics}
\label{sec:setup}

We evaluate \nextron on NVIDIA and AMD GPUs. \Cref{sec:main,sec:amd} report throughput on NVIDIA H100, AMD MI325X,
NVIDIA H200 and NVIDIA B300 GPUs, \cref{sec:scaling} scales MoE training to 224 GPUs, \cref{sec:longctx} trains on sequences of up to
one million tokens, and \cref{sec:ext} adds FP8 matrix multiplications and the Muon optimizer. \Cref{sec:published} compares \nextron with Megatron
Bridge, Megatron Core and DeepSpeed ZeRO-3 on the same models, \cref{sec:convergence} tests convergence, and
\cref{sec:rl} uses \nextron as the policy-update backend of online RL.

The H100 experiments in \cref{sec:main,sec:scaling,sec:longctx,sec:ext,sec:published,sec:sftquality,sec:rl} use H100 SXM
GPUs (80\,GB), with eight GPUs per node, NVLink for intra-node communication, and RDMA for inter-node communication. 
AMD experiments use a single node with eight Instinct MI325X GPUs (256\,GB). For comparison, \cref{sec:amd} also
includes results from a single node with eight NVIDIA H200 SXM GPUs (141\,GB), which \cref{sec:parity} also uses,
and from a single node with eight NVIDIA B300 SXM GPUs (2.1\,TB in total; \citealp{hgxb300}). Unless stated otherwise, every \nextron run computes in BF16 and keeps
FP32 master weights, gradients and Adam states in host memory. 
We report token throughput in tokens per second per GPU, compute
throughput in model TFLOPS per GPU, and MFU. MFU is computed by dividing the model FLOPs per step by
the wall-clock step time, the number of GPUs, and the dense BF16
peak throughput per GPU. The latter is 989 TFLOPS for both the
H100 \citep{h100} and H200 \citep{h200}, 1,307.4 TFLOPS for
the MI325X \citep{mi325x}, and 2,250 TFLOPS for the B300 \citep{hgxb300}. All TFLOPS and MFU values reported for \nextron follow the same
FLOP-counting convention (\cref{app:flops}): each training step
counts three times the forward FLOPs, excludes recomputation,
and counts attention token pairs only within individual samples.
\Cref{app:configs} provides the configuration of each run.

%% file: sections/03_h100.tex

\section{NVIDIA H100: 14 models on 8 to 224 GPUs}
\label{sec:main}

\Cref{fig:results}a presents \nextron's training performance across 14 open models \citep{nexcloud}, and \cref{tab:main} in \cref{app:configs} lists each run
with its training data and sample lengths. All five dense models, ranging from 4B to 30B parameters, are trained on a single node each, achieving 44.8--54.9\% MFU and 443--543 TFLOPS per GPU. Qwen3.5-9B reaches 54.9\%,
and four of the five exceed 45\%. The nine MoE models run on one to
28 nodes, achieving 16.5--41.1\% MFU. MiniMax-M3.1-Flash reaches 41.1\% on 32 GPUs, while MiMo-V2.6-Flash reaches 36.7\%; Kimi-K3.1-Pro, the largest model in this report at 2.8T parameters, trains on 224 GPUs at 34.6\% MFU and 342.7 TFLOPS per GPU. MoE
models perform less computation per parameter moved than dense models, so the same engine reaches a lower MFU on
them.

%% file: sections/04_amd.tex
\section{GPU-agnostic training}
\label{sec:amd}

\begin{figure}[t]
\centering
\includegraphics[width=\linewidth]{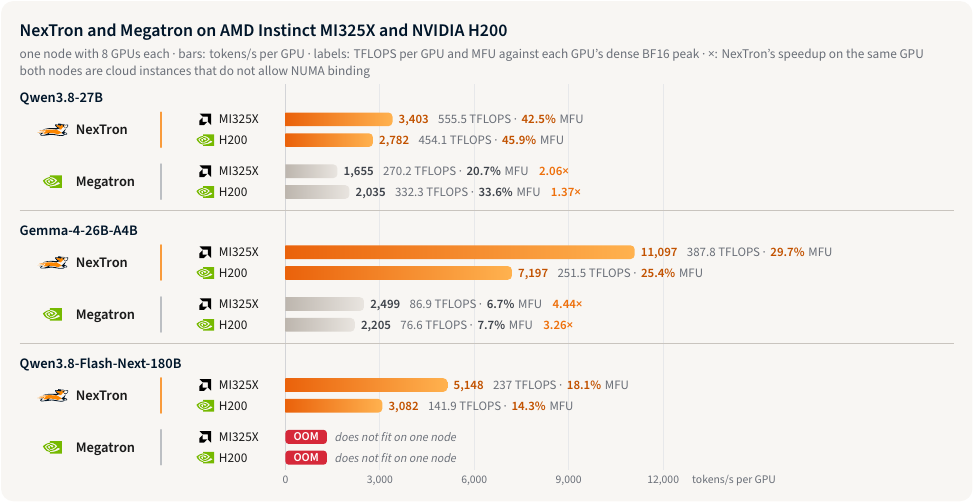}
\caption{\nextron and Megatron on AMD Instinct MI325X and NVIDIA H200 SXM GPUs, using a single eight-GPU node per
run and the same models and data. Both nodes are cloud instances that do not allow NUMA binding. For each model, the \nextron runs on the MI325X and H200 nodes come first and the
Megatron runs on the same two nodes below them; Megatron runs on ROCm on the MI325X. The label on each Megatron bar
gives \nextron's throughput relative to Megatron on the same GPU. Megatron cannot fit Qwen3.8-Flash-Next-180B on a single node with either GPU (OOM). Bars give tokens per second per
GPU, and labels give model TFLOPS per GPU and MFU
relative to each GPU's dense BF16 peak. \nextron uses BF16 computation with FP32 master weights and Adam states on
both platforms.}
\label{fig:gpu}
\end{figure}

\nextron is GPU-agnostic: the same engine trains the same models on NVIDIA and AMD GPUs, using BF16
computation with FP32 master weights and Adam states. On a single node with eight AMD Instinct MI325X GPUs, it trains six of
the models in \cref{tab:main} (\cref{fig:results}b). The three dense models reach 41.0--45.6\% MFU: Qwen3.5-9B
sustains 595.7 TFLOPS per GPU (45.6\%), the highest per-GPU TFLOPS among the MI325X runs, while Qwen3.8-27B and
Muse-Glimmer-30B reach 42.5\% and 41.0\%, respectively. The three MoE models reach 18.1--29.7\% MFU, led by Gemma-4-26B-A4B, and the
180B-parameter Qwen3.8-Flash-Next trains on a single node at 5,148 tokens per second per GPU.

\paragraph{The MI325X outpaces the H200} With \nextron, GPU choice becomes a question of hardware performance rather than software compatibility. On
the same models and data, a single node with eight AMD Instinct MI325X GPUs trains 1.22--1.67$\times$ as many tokens
per second as a single node with eight NVIDIA H200 SXM GPUs \citep{h200} (\cref{fig:gpu}): 11,097 against 7,197
tokens per second per GPU on Gemma-4-26B-A4B (1.54$\times$), 3,403 against 2,782 on Qwen3.8-27B (1.22$\times$),
and 5,148 against 3,082 on Qwen3.8-Flash-Next-180B (1.67$\times$). On the 180B-parameter model, the MI325X node,
with 256\,GB of HBM per GPU, trains on 160K-token packed sequences, while the H200 node, with 141\,GB per GPU,
trains on 64K-token sequences. 

\paragraph{\nextron against Megatron on both GPUs}
On the same MI325X node, \nextron processes 4.44$\times$ as many tokens per
second as ROCm + Megatron (Megatron Core and Megatron Bridge \citep{megatroncore}
running on ROCm) on Gemma-4-26B-A4B (11,097 against 2,499), and 2.06$\times$
as many on Qwen3.8-27B (3,403 against 1,655) (\cref{fig:gpu}).
On the same H200 node, \nextron processes 3.26$\times$ as many tokens per second as Megatron on Gemma-4-26B-A4B
(7,197 against 2,205) and 1.37$\times$ as many on Qwen3.8-27B (2,782 against 2,035).
Megatron cannot fit Qwen3.8-Flash-Next-180B on a single node with either GPU, whereas
\nextron trains it at 5,148 tokens per second per GPU on the MI325X node and 3,082 on the H200 node. 

\paragraph{Relative GPU performance across training engines}
With Megatron, the MI325X node processes 1.13$\times$ as many tokens per second as the H200 node
on Gemma-4-26B-A4B (2,499 vs.\ 2,205) and 0.81$\times$ as many on Qwen3.8-27B
(1,655 vs.\ 2,035), while neither node can fit Qwen3.8-Flash-Next-180B
(\cref{fig:gpu}). With \nextron, the corresponding throughput ratios are
1.54$\times$ and 1.22$\times$, respectively, and the MI325X node trains the
180B-parameter model at 5,148 tokens per second per GPU.
\Cref{app:configs} details the configurations for all runs.

\label{sec:b300}

\begin{figure}[t]
\centering
\includegraphics[width=\linewidth]{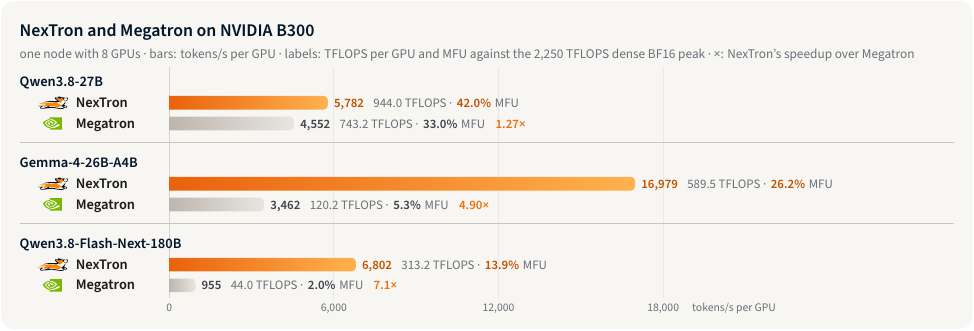}
\caption{\nextron and Megatron on a single node with eight NVIDIA B300 GPUs, on the models and data of \cref{fig:gpu}.
Bars give tokens per second per GPU, and labels give
model TFLOPS per GPU and MFU relative to the 2,250 TFLOPS dense BF16 peak of the B300. The label on each Megatron bar
gives \nextron's throughput relative to Megatron. \nextron uses BF16 computation with FP32 master weights and
Adam states.}
\label{fig:b300}
\end{figure}

\paragraph{\nextron on NVIDIA B300} On a single node with eight NVIDIA B300 GPUs \citep{hgxb300}, \nextron remains ahead of Megatron on every model
(\cref{fig:b300}). On Qwen3.8-27B, it processes 5,782 tokens per second per GPU at 944.0 TFLOPS per GPU (42.0\% MFU),
1.27$\times$ Megatron's 4,552. On Gemma-4-26B-A4B, it processes 16,979 tokens per second per GPU on 256K-token packed
sequences, 4.90$\times$ Megatron's 3,462 on 128K-token sequences. On Qwen3.8-Flash-Next-180B, \nextron processes 6,802
tokens per second per GPU on 128K-token sequences, 7.1$\times$ Megatron's 955, which fits the model on the node only
with 32K-token sequences. \Cref{app:configs} gives the configurations.

%% file: sections/05_scaling.tex
\section{Scaling}
\label{sec:scaling}

We measure weak scaling on H100 GPUs: each GPU processes the same number of tokens per step at every scale.
Under ideal scaling, per-GPU throughput remains constant and total throughput grows linearly with the GPU count
(\cref{fig:results}c,d). When pre-training a 35B-A4B MoE model with the Muon optimizer \citep{muon}, \nextron
achieves 4.06 PFLOPS on 8 GPUs and 110.9 PFLOPS on 224 GPUs. Relative to ideal linear scaling, efficiency is
100.6\% at 16 GPUs, 99.2\% at 160 GPUs, and 97.5\% at both 216 and 224 GPUs.
For Qwen3.8-Flash-Next-180B, total throughput increases from 2.50 PFLOPS on 16 GPUs to 9.98 PFLOPS
on 64 GPUs, reaching 99.8\% of ideal linear scaling, with per-GPU throughput remaining within
155.9--156.5 TFLOPS across all scales. \Cref{app:configs} gives the configurations.

%% file: sections/06_longctx.tex
\section{Long-context training}
\label{sec:longctx}

\begin{figure}[!htb]
\centering
\includegraphics[width=\linewidth]{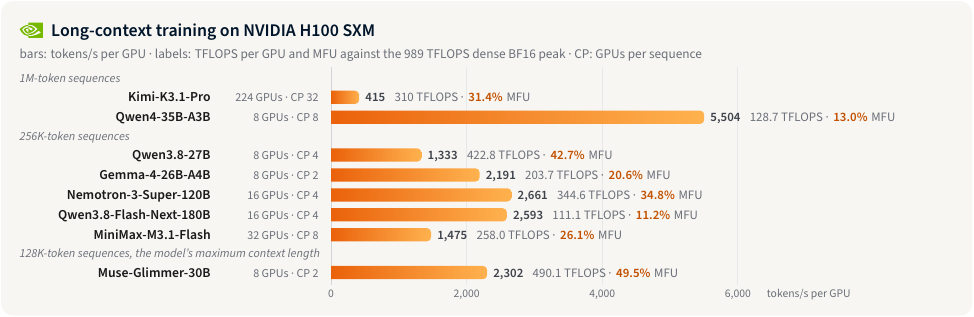}
\caption{Long-context training on H100 SXM GPUs. Bars give tokens per second per GPU, and labels give model TFLOPS
per GPU, attention included, and MFU relative to the 989 TFLOPS dense BF16 peak. CP is the number of GPUs that share each
sequence through context parallelism. All runs use BF16 computation with FP32 master weights and Adam states.}
\label{fig:longctx}
\end{figure}

Long sequences move the bottleneck from weights to activations and attention: activation memory grows linearly with
sequence length, and attention FLOPs grow quadratically. \nextron handles both. It keeps model
states in host memory, which leaves GPU memory for activations, and with context parallelism it splits each sequence,
with its activations and attention computation, across several GPUs. \Cref{fig:longctx} reports
full-parameter training on sequences of 256K and 1M tokens, as well as sequences of 128K tokens for Muse-Glimmer-30B, corresponding to its maximum context length. At 256K, Qwen3.8-27B trains at 42.7\% MFU on one node and Nemotron-3-Super-120B at 34.8\% on two.
Muse-Glimmer-30B maintains 49.5\% MFU at 128K, compared with 50.3\% in
\cref{tab:main}. At one million tokens per sequence, Qwen4-35B-A3B trains on a single node at 5,504 tokens per
second per GPU, and Kimi-K3.1-Pro, with 2.8T parameters, trains on 224 GPUs at 310 TFLOPS per GPU
(31.4\% MFU). \Cref{tab:longctx} lists step times and configurations.

%% file: sections/07_extensibility.tex
\FloatBarrier
\section{Extensibility: FP8 and the Muon optimizer}
\label{sec:ext}

\begin{figure}[!htb]
\centering
\includegraphics[width=\linewidth]{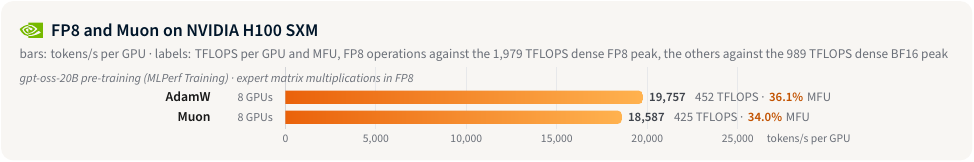}
\caption{FP8 matrix multiplications with AdamW and Muon:
gpt-oss-20B MoE pre-training (MLPerf Training) on a single node
with eight H100 SXM GPUs, a global batch size of 192 sequences
of 8,192 tokens each, and gradient clipping at 1.0. Expert matrix
multiplications run in FP8. Bars show tokens per second per GPU;
labels indicate model TFLOPS per GPU and MFU, with FP8 operations
normalized to the 1,979 TFLOPS dense FP8 peak and all other
operations to the 989 TFLOPS dense BF16 peak.}
\label{fig:ext}
\end{figure}


\nextron's RAM-centric architecture is agnostic to both layer
arithmetic and the optimizer update rule. We demonstrate this on
the gpt-oss-20B MoE pre-training benchmark of MLPerf Training
\citep{mlperf}: a 20B-parameter model with 32 experts per layer
and four active per token \citep{gptoss}, pre-trained on C4
\citep{c4} with 8,192-token sequences, on a single node with eight
H100 GPUs, a global batch size of 192 sequences and gradient
clipping at 1.0 (\cref{fig:ext}). The expert matrix multiplications
run in FP8 \citep{fp8formats}, E4M3 in the forward pass and E5M2
for activation gradients, with weight gradients in BF16. With
AdamW \citep{adamw} as the baseline optimizer, \nextron sustains
19,757 tokens per second per GPU and 452 TFLOPS per GPU
(36.1\% MFU), with FP8 operations counted against the 1,979 TFLOPS
dense FP8 peak of the H100. With Muon \citep{muon,moonlight} in
place of AdamW, it sustains 18,587 tokens per second per GPU
and 425 TFLOPS per GPU (34.0\% MFU): a step takes 10.58\,s
against 9.96\,s, and the backward pass takes 7.60\,s against
7.68\,s. The 35B-A4B pre-training experiment in
\cref{sec:scaling} also runs with Muon.


%% file: sections/08_comparison.tex
\section{Same-model comparison with Megatron and DeepSpeed}
\label{sec:published}

\begin{figure}[!htb]
\centering
\includegraphics[width=\linewidth]{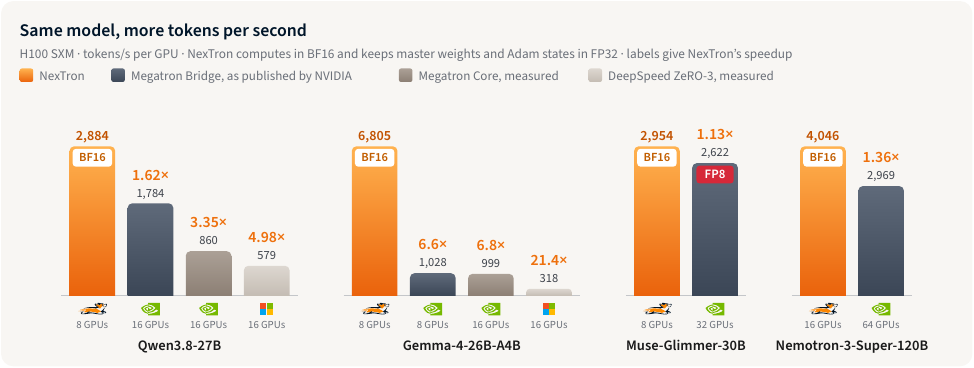}
\caption{Tokens per second per GPU on the same models using H100 SXM GPUs. \nextron computes in BF16 with FP32 master weights
and Adam states; labels indicate its speedup over each baseline, and the GPU count of each run is shown below its bar.
Megatron Bridge values are the fastest full-parameter H100 runs NVIDIA publishes for each model; the
Muse-Glimmer-30B run uses FP8 matrix multiplications. Megatron Core and DeepSpeed ZeRO-3 values come from our
prior benchmarking experiments \citep{nextronblog}, under the conditions in \cref{app:baselines}.}
\label{fig:compare}
\end{figure}

We compare systems on the same model in tokens per second per GPU, a metric that does not depend on how each system
counts FLOPs (\cref{fig:compare}). For Megatron Bridge, NVIDIA publishes H100 runs for four of the models listed in
\cref{tab:main} \citep{mbgemma4,mbmuse,mbnemotron3super,mbqwen38}; we take the fastest full-parameter run on each
model page. For Megatron Core and DeepSpeed ZeRO-3, we report measurements from our prior benchmarking experiments on two
of the models \citep{nextronblog}, conducted with ms-swift as the frontend \citep{msswift}. We found no published H100 throughput results for
the other models.

\nextron outperforms every competing system on every model compared. Against Megatron Bridge, it processes 1.62$\times$ the
tokens per second per GPU on Qwen3.8-27B using half as many GPUs, 6.6$\times$ on Gemma-4-26B-A4B using the same number of GPUs and
1.36$\times$ on Nemotron-3-Super-120B using one-quarter as many GPUs. On Muse-Glimmer-30B, NVIDIA's fastest run uses FP8 matrix
multiplications on four times as many GPUs; \nextron, in BF16, achieves 1.13$\times$ its throughput and
2.05$\times$ that of the fastest BF16 run. Against Megatron Core and DeepSpeed ZeRO-3, \nextron is 3.35$\times$ and
4.98$\times$ faster on Qwen3.8-27B, and 6.8$\times$ and 21.4$\times$ faster on Gemma-4-26B-A4B. The gap is widest on
Gemma-4-26B-A4B, a fine-grained MoE model whose low computational cost per token leaves GPU-resident backends bound by
memory and communication: on the same eight GPUs, NVIDIA's own recipe recomputes every activation and processes
1,028 tokens per second per GPU, whereas \nextron processes 6,805.

The Megatron Bridge runs follow NVIDIA's published recipes (\cref{app:baselines}) with 10 to 100 steps; the
Gemma-4-26B-A4B recipe is a fine-tuning recipe. The experimental conditions differ in two respects. \emph{Sequence length}:
Megatron Bridge trains on full 4,096-token sequences of mock or public data; \nextron trains on real SFT samples
(mean lengths 661 to 1,534 tokens on Dolci and MedCalc, and $\approx$14K tokens on LongAlign-10k for Gemma-4-26B-A4B), packed into longer sequences, and attention is computed only within each sample, so its
attention cost differs from that of a full 4,096-token sequence.
\emph{Tokens per step}: throughput varies with the number of tokens per step. Megatron Bridge processes 192 sequences (786,432 tokens) per step on Muse-Glimmer-30B, 32
(131,072 tokens) on Gemma-4-26B-A4B and 1,280 (5.24M tokens) on Nemotron-3-Super-120B; \nextron processes 640
samples (about 394K tokens) per step on Muse-Glimmer-30B, and 1,048,576 tokens per step on both Gemma-4-26B-A4B (about 75 samples) and Nemotron-3-Super-120B (about 1,730 samples). The Megatron Core and DeepSpeed ZeRO-3 runs use 16 GPUs and a multimodal SFT mix with sequences of up to
32K tokens. For every baseline, we use the fastest value its source reports. On LongAlign-10k samples with mean lengths ranging from 12.5K to 14.7K tokens, \nextron remains faster than every baseline on every model compared (\cref{tab:mbla}).

%% file: sections/08b_convergence.tex
\FloatBarrier
\section{Convergence testing}
\label{sec:convergence}

A faster engine is useful only if it preserves training quality. We evaluate \nextron in three respects: training loss compared
with Megatron on identical data, the downstream quality of
fine-tuned models, and the stability of a long pre-training run.

\subsection{Loss parity with Megatron}
\label{sec:parity}

\begin{figure}[!htb]
\centering
\includegraphics[width=\linewidth]{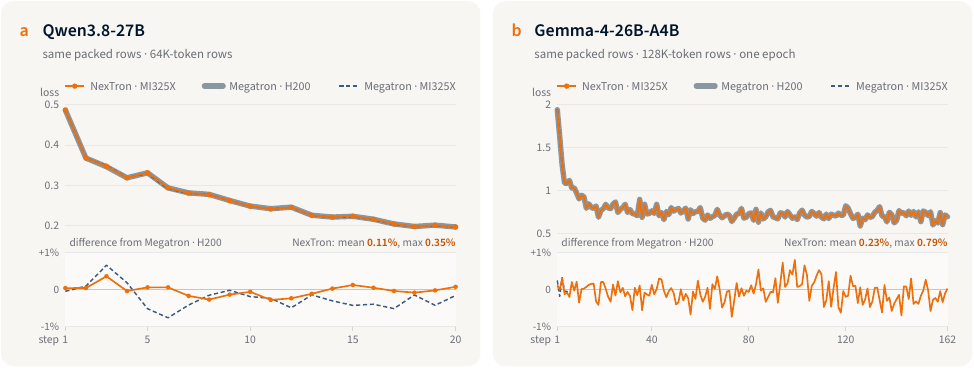}
\caption{Loss of \nextron and Megatron on the same packed rows with the same optimizer settings, on one node with eight
GPUs per run. Top: loss per step. Bottom: each run's difference from Megatron on H200, as a percentage of its loss.
On Gemma-4-26B-A4B, the Megatron run on MI325X ends early because of kernel bugs in Megatron on ROCm.}
\label{fig:conv_parity}
\end{figure}

We train Qwen3.8-27B and Gemma-4-26B-A4B starting from their released weights using \nextron and with Megatron Core 0.22 and
Megatron Bridge \citep{megatroncore} on the same packed rows: \nextron records the rows it trains on, and Megatron
reads them in the same order. Both use Adam with $\beta_2 = 0.999$, a constant learning rate of $10^{-5}$, no
gradient clipping, loss averaged over tokens and, on Gemma-4-26B-A4B, no router auxiliary loss. Megatron runs on an
H200 node and on an MI325X node, and \nextron on the MI325X node (\cref{fig:conv_parity}). On Qwen3.8-27B, on
64K-token rows, \nextron's loss differs from Megatron's on H200 by 0.11\% on average and by at most 0.35\%,
smaller than the difference between Megatron's losses on the two GPU architectures (0.31\% on average, at most 0.76\%). With the learning rate set
to zero, which isolates the forward computation, the two engines' losses differ by at most 0.07\%. On
Gemma-4-26B-A4B, over one epoch of LongAlign-10k \citep{longalign}, comprising 162 steps of 128K-token rows, \nextron's loss
differs from Megatron's on H200 by 0.23\% on average and by at most 0.79\%, and the mean loss over the epoch is
0.7611 for \nextron and 0.7615 for Megatron.

\subsection{Downstream quality after fine-tuning}
\label{sec:sftquality}

\begin{figure}[!htb]
\centering
\includegraphics[width=\linewidth]{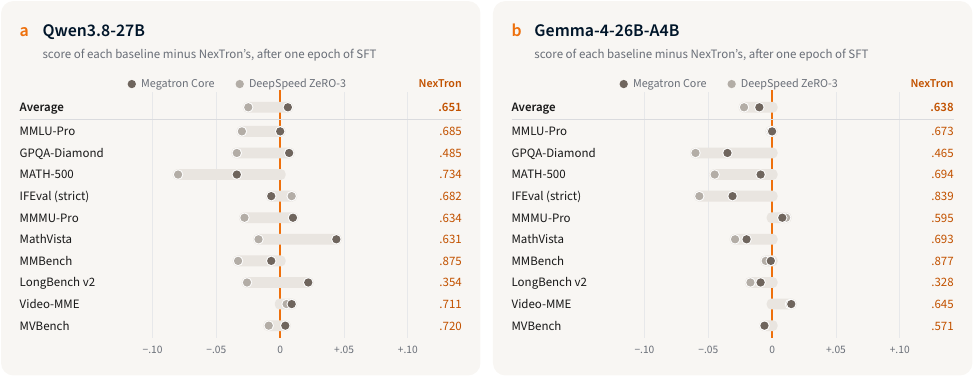}
\caption{Benchmark scores after one epoch of SFT with each backend, from our prior benchmarking experiments \citep{nextronblog}.
Dots give each baseline's score minus \nextron's; the column on the right gives \nextron's score. Average is the mean
over the ten benchmarks.}
\label{fig:sft_quality}
\end{figure}

In our prior benchmarking experiments \citep{nextronblog}, we fine-tuned Qwen3.8-27B and Gemma-4-26B-A4B with \nextron, Megatron
Core and DeepSpeed ZeRO-3 using the same frontend, ms-swift \citep{msswift}, with identical hyperparameters: one
epoch in BF16 on a multimodal SFT mix of long-context text, image and video data, sequences of up to 32,768 tokens, a
learning rate of $10^{-5}$ with cosine decay and 3\% warm-up, weight decay of 0.1 and an effective batch size of
256, on two nodes of eight H100 GPUs. \Cref{fig:sft_quality} compares the final checkpoints on ten benchmarks
covering knowledge, reasoning, mathematics, instruction following, image and video understanding and long contexts.
Averaged across the ten benchmarks, the mean scores
for Qwen3.8-27B and Gemma-4-26B-A4B trained with \nextron are
0.651 and 0.638, respectively, against 0.657 and 0.628 for
Megatron Core and 0.626 and 0.616 for DeepSpeed ZeRO-3.
On every benchmark, \nextron's score is within 0.044 of
Megatron Core's.

\subsection{Stability in pre-training}
\label{sec:pretrainstability}

\begin{figure}[!htb]
\centering
\includegraphics[width=\linewidth]{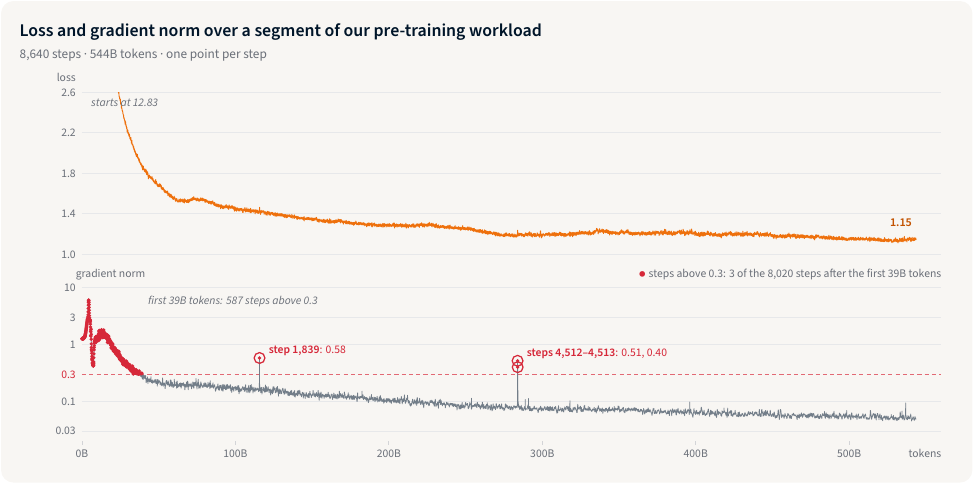}
\caption{Loss and gradient norm per step over a segment of our pre-training run with \nextron, plotted against the cumulative number of training tokens. The loss axis is truncated at 2.6. Red dots mark steps with a gradient norm above 0.3; circled dots mark
those after the first 39B tokens.}
\label{fig:pretrain}
\end{figure}

\Cref{fig:pretrain} shows a segment of our pre-training run with \nextron: 8,640 steps and 544B tokens.
The loss falls from 12.83 to 1.15. After the first 39B tokens, the gradient norm stays below 0.3 on all but three of
the remaining 8,020 steps, at step 1,839 (0.58) and steps 4,512 and 4,513 (0.51 and 0.40), and returns to 0.15
and 0.16 on steps 1,840 and 4,514. Over the last
6,640 steps, the median gradient norm is 0.071 and its
99th percentile is 0.152.

%% file: sections/10_rl.tex
\FloatBarrier
\section{Online reinforcement learning}
\label{sec:rl}

\nextron can also serve as the policy-update backend for online RL. We first compare it with other RL stacks on the same
model and GPUs, then run GRPO on eight models.

\begin{figure}[t]
\centering
\includegraphics[width=\linewidth]{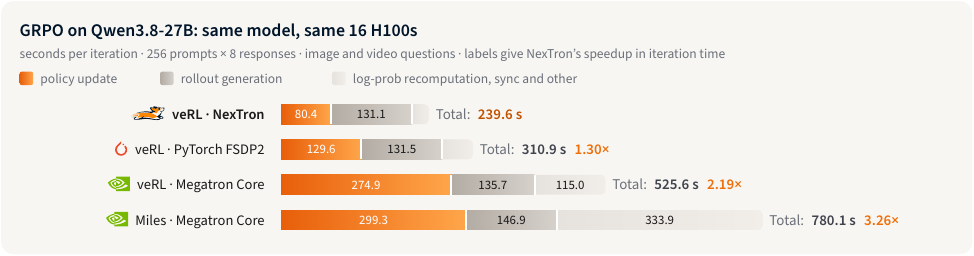}
\caption{GRPO on Qwen3.8-27B on two nodes with eight H100 SXM GPUs each, with identical settings for every system; baseline
times from our prior benchmarking experiments \citep{nextronblog}. Seconds per iteration, split into the policy update, rollout generation, and
log-probability recomputation, weight synchronization and other overheads. Within veRL, only the backend differs;
Miles uses Megatron Core with SGLang rollouts. The number after each bar is the total time per iteration, followed by
\nextron's speedup.}
\label{fig:rlcompare}
\end{figure}

\paragraph{Against veRL and Miles} In our prior benchmarking experiments \citep{nextronblog}, we trained Qwen3.8-27B with GRPO on
image and video questions from ViRL39K and Video-R1 \citep{virl,videor1}, on two nodes with eight H100 GPUs each, with the
same settings for every system: 256 prompts per iteration with eight responses of up to 2,048 tokens each, one
optimizer step per iteration, a learning rate of $10^{-6}$, a clipping threshold of 0.2, no KL penalty, gradient clipping at
1.0 and a sampling temperature of 1.0. Within veRL \citep{verl}, which generates rollouts with vLLM, only the backend
changes: \nextron, PyTorch FSDP2 \citep{fsdp} or Megatron Core \citep{megatroncore}. Miles \citep{miles} runs
Megatron Core with SGLang rollouts \citep{sglang}. The baseline times are taken from those experiments. \nextron completes an
iteration in 239.6\,s, compared with 310.9\,s for FSDP2,
525.6\,s for Megatron Core and 780.1\,s for Miles, corresponding
to 1.30$\times$, 2.19$\times$ and 3.26$\times$ the iteration
throughput, respectively (\cref{fig:rlcompare}). Rollout
generation takes 131--136\,s in every veRL configuration, so the gain comes from the backend. The policy update takes
80.4\,s compared with 129.6, 274.9 and 299.3\,s, 1.61--3.72$\times$ faster. Log-probability recomputation,
weight synchronization and other overheads take 28.1\,s against 49.8 and 115.0\,s within veRL: more tokens per pass
means fewer passes for recomputation. Scores on ten benchmarks are
comparable across all systems \citep{nextronblog}.

\paragraph{Eight models} We train eight models listed in \cref{tab:main} with GRPO
\citep{grpo} on the 14,116 English problems from DAPO-Math-17k \citep{dapo}, rewarding the final boxed answer. In each
iteration, vLLM 0.34 \citep{vllm} samples eight responses per prompt on the same GPUs, \nextron applies one optimizer
step to all responses, and the updated weights are synchronized with vLLM. All runs share one recipe: a learning rate of
$10^{-6}$, a clipping threshold of 0.2, no KL penalty, gradient clipping at 1.0 and a sampling temperature of 1.0, with BF16
computation and FP32 master weights and Adam states. The number of prompts per iteration scales with the GPU count, from 64 on one
node to 768 on 12 nodes.

\begin{figure}[t]
\centering
\includegraphics[width=\linewidth]{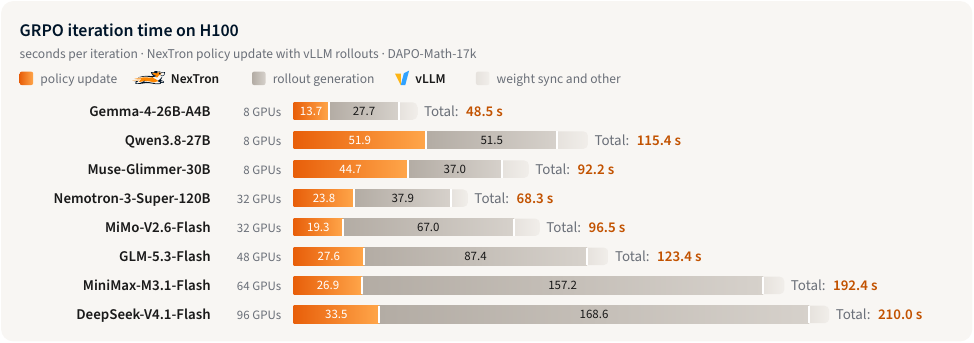}
\caption{GRPO iteration time on H100 SXM GPUs, split into the \nextron policy update, rollout generation with vLLM,
and weight synchronization with other overheads; the number after each bar is the total time per iteration.}
\label{fig:rl}
\end{figure}

An iteration takes 48.5\,s for Gemma-4-26B-A4B on 8 GPUs and 210.0\,s for DeepSeek-V4.1-Flash on 96 GPUs
(\cref{fig:rl}); \cref{tab:rl} in \cref{app:configs} lists the time spent for each phase. The policy update takes 13.7--51.9\,s at 1,851--7,110 tokens per second per GPU, 72--104\% of
the corresponding SFT throughput in \cref{tab:main}, and weight
synchronization takes 2.1--6.7\,s. For the dense Qwen3.8-27B and Muse-Glimmer-30B, the policy update and generation
take similar amounts of time. On the largest MoE models, generation dominates, taking 81.7\% of the iteration for
MiniMax-M3.1-Flash and 80.3\% for DeepSeek-V4.1-Flash, compared with 14.0\% and 16.0\%, respectively, for the
policy update.

%% file: sections/11_related.tex
\FloatBarrier
\section{Related Work}
\label{sec:related}

\paragraph{GPU-resident training backends} Megatron-LM \citep{megatronlm} partitions models with tensor, pipeline
and expert parallelism; NVIDIA reports H100 throughput for Megatron Core and Megatron Bridge, as well as in studies of MoE training at scale \citep{mcoremoe,megatronbridge,megatroncore,moefolding}. ZeRO \citep{zero} and PyTorch FSDP
\citep{fsdp} shard model states across data-parallel GPUs; TorchTitan \citep{torchtitan} and LLM Foundry
\citep{llmfoundry} build PyTorch-native training stacks on FSDP, and large-scale pre-training efforts for models such as Llama 3 \citep{llama3} and Nemotron-4 \citep{nemotron4} use thousands of GPUs.
All of these keep model states in GPU
memory during the step.

\paragraph{Host memory for model states} ZeRO-Offload \citep{zerooffload} moves optimizer states and the optimizer
step to the CPU. MegaTrain \citep{megatrain} stores parameters and optimizer states in host memory and streams
layers to a single GPU, training 100B+ parameter models at full precision on one device. 
\nextron builds a RAM-centric architecture around FP32 persistent model states, co-scheduling layer streaming and
gradient synchronization. It supports both NVIDIA and AMD hardware and scales from 8 GPUs on a single node to 224 GPUs
across 28 nodes.

\paragraph{Precision of model states} Mixed-precision training keeps FP32 master weights because 16-bit weights
discard small updates \citep{mixedprecision}, and training with BF16 weights converges worse \citep{bf16revisit}.
BF16 has 8 significant bits, so a BF16 weight ignores any change smaller than 0.2--0.4\% of its magnitude: at a
fine-tuning learning rate of $10^{-5}$, an Adam step, of the order of the learning rate, cannot change any BF16 weight
larger in magnitude than 0.005. \nextron keeps master weights and Adam states in FP32.

\paragraph{Training frameworks} ms-swift \citep{msswift}, veRL \citep{verl} and Miles \citep{miles} orchestrate SFT
and RL workflows on top of a backend engine. \nextron serves as such a backend.

%% file: sections/12_conclusion.tex
\section{Conclusion}
\label{sec:conclusion}

The GPU memory wall in training is a placement problem, not a precision problem. \nextron moves every persistent
model state off the GPU and leaves the GPU the work only the GPU can do. With BF16 computation and FP32 master
weights and Adam states, it reaches 54.9\% MFU on NVIDIA H100 and 45.6\% on AMD MI325X, trains a 2.8T-parameter
model on 224 GPUs, scales nearly linearly to 224 GPUs, trains on sequences of one million tokens, and outpaces Megatron Bridge, Megatron Core and DeepSpeed
ZeRO-3 by 1.13--21.4$\times$ on every model for which a direct comparison is available. In online RL, it completes GRPO
iterations 1.3--3.3$\times$ faster than veRL and Miles on the same GPUs. Through this work, we hope to have shown that scaling intelligence is not just about acquiring more or better GPUs, but also about making better use of the ones we already have. We can train larger and more capable models without a proportional increase in cost, energy consumption, or environmental impact. Intelligence is expensive to scale. But how expensive it is depends on how well we compute.

%% file: sections/app_flops.tex
\section{FLOP counting}
\label{app:flops}

Every TFLOPS and MFU value of \nextron in this report uses one FLOP count. A training step counts three times the
forward FLOPs, the backward pass counting twice the forward; recomputation is not counted. The forward FLOPs have
three parts.
\begin{itemize}
\item \textbf{Matrix multiplications.} Two FLOPs per multiply--accumulate per token, over every matrix
multiplication of every layer, including the router and the output projection. MoE layers count only the activated
experts, shared experts included. The input embedding counts six FLOPs per parameter per token in a step.
Multi-token prediction heads and vision encoders that do not run are not counted.
\item \textbf{Attention.} Each attention layer counts $2h(d_{qk}+d_v)$ FLOPs per causal token pair, for $h$ heads
with query--key dimension $d_{qk}$ and value dimension $d_v$. Token pairs are counted within each sample only, as
packed samples do not attend to each other. For samples of lengths $L_i$, full attention counts
$\sum_i L_i(L_i+1)/2$ pairs; a sliding window of $W$ tokens counts $\sum_i \bigl(WL_i - W(W-1)/2\bigr)$, with
samples shorter than the window counted as full attention; sparse attention counts the pairs it actually attends.
\item \textbf{Recurrences.} Linear-attention and state-space layers, such as Gated DeltaNet and Mamba layers, add
the FLOPs of their recurrences.
\end{itemize}
FLOPs are counted on the real sample lengths. MFU divides the FLOPs of a step by the
wall-clock step time $T$, the number of GPUs $N$ and the GPU's dense BF16 peak: 989 TFLOPS for the H100 and H200,
1,307.4 TFLOPS for the MI325X, and 2,250 TFLOPS for the B300 (NVIDIA lists 36 PFLOPS of sparse BF16 for an
eight-GPU HGX B300, twice the dense rate; \citealp{hgxb300}). In runs with FP8 matrix multiplications, the FP8 FLOPs $F_{\mathrm{FP8}}$ count
against the 1,979 TFLOPS dense FP8 peak of the H100 and the remaining FLOPs $F_{\mathrm{BF16}}$ against the BF16
peak:
\[
\mathrm{MFU} = \frac{F_{\mathrm{BF16}}/989 + F_{\mathrm{FP8}}/1{,}979}{T\,N},
\]
with FLOPs in TFLOP and $T$ in seconds.

%% file: sections/app_configs.tex
\section{Run configurations}
\label{app:configs}

Unless stated otherwise, \nextron runs compute in BF16 and keep FP32 master weights, gradients and Adam states in
host memory. Model FLOPs follow \cref{app:flops}, and token throughput counts sample tokens only.

\paragraph{NVIDIA H100 throughput} \Cref{tab:main} lists the runs in \cref{fig:results}a with their data and throughput.
On Gemma-4-26B-A4B, each GPU packs its samples into one sequence of 131,072 tokens, so that a step holds 1,048,576
tokens (about 75 samples); Nemotron-3-Super-120B packs 65,536 tokens per GPU, 1,048,576 tokens and about 1,730
samples per step on 16 GPUs. Muse-Glimmer-30B takes 640 samples per step, about 49K tokens per GPU.

\begin{table}[h]
\centering
\caption{\nextron on NVIDIA H100 SXM GPUs. GPUs are given as nodes $\times$ GPUs per node. Dolci denotes subsets of
Dolci-Instruct-SFT \citep{dolci} restricted to samples of at most 8,192 tokens, with 20,000 or 5,000 samples; ``no
tools'' excludes samples with tool calls. Tulu-3 IF is the persona-driven instruction-following set of Tulu 3
\citep{tulu3}. LongAlign subsets are drawn from LongAlign-10k \citep{longalign}. Lengths are in tokens
(K $=$ 1,024). All runs compute in BF16 with FP32 master weights and Adam states; MFU is against the 989 TFLOPS
dense BF16 peak.}
\label{tab:main}
\footnotesize
\setlength{\tabcolsep}{4pt}
\begin{tabular}{l c l r r r r r}
\toprule
\tablehead{Model} & \tablehead{GPUs} & \tablehead{Data} & \tablehead{Mean len.} & \tablehead{Max len.} &
\tablehead{Tok/s/GPU} & \tablehead{TF/GPU} & \tablehead{MFU} \\
\midrule
\grouprow{8}{Dense} \\
Qwen3.5-4B              & 1$\times$8  & Dolci, 20K               &    775 & 8.1K & 14,887 & 443.1 & 44.8\% \\
Olmo-3-7B               & 1$\times$8  & Dolci, 20K               &    775 & 8.1K & 10,558 & 473.6 & 47.9\% \\
Qwen3.5-9B              & 1$\times$8  & Dolci, 5K                &    779 & 8.1K &  9,980 & 543.2 & \best{54.9\%} \\
Qwen3.8-27B             & 1$\times$8  & MedCalc distillation, 1K &  1,534 & 5.5K &  2,884 & 472.1 & 47.7\% \\
Muse-Glimmer-30B        & 1$\times$8  & Dolci, 20K, no tools     &    661 & 8.1K &  2,954 & 497.6 & 50.3\% \\
\midrule
\grouprow{8}{Mixture-of-experts} \\
Gemma-4-26B-A4B         & 1$\times$8  & LongAlign                & $\approx$14K & 64K &  6,805 & 237.5 & 24.0\% \\
Qwen4-35B-A3B           & 1$\times$8  & Dolci, 20K               &    775 & 8.1K & 10,872 & 259.1 & 26.2\% \\
Nemotron-3-Super-120B   & 2$\times$8  & Dolci, 20K, no tools     &    661 & 8.1K &  4,046 & 316.5 & 32.0\% \\
Qwen3.8-Flash-Next-180B & 2$\times$8  & Tulu-3 IF                &    417 & 9.9K &  3,999 & 163.7 & 16.5\% \\
MiMo-V2.6-Flash         & 4$\times$8  & LongAlign, 2K            & 14,213 &  32K &  3,553 & 363.5 & 36.7\% \\
MiniMax-M3.1-Flash      & 4$\times$8  & LongAlign, 2K            & 14,213 &  32K &  2,439 & 406.2 & \best{41.1\%} \\
GLM-5.3-Flash           & 4$\times$8  & LongAlign, 2K            & 14,213 &  32K &  2,854 & 312.2 & 31.6\% \\
DeepSeek-V4.1-Flash     & 8$\times$8  & LongAlign, 8K            & $\approx$14K & 32K & 2,558 & 282.4 & 28.5\% \\
Kimi-K3.1-Pro           & 28$\times$8 & LongAlign                & $\approx$14K & 32K &   530 & 342.7 & 34.6\% \\
\bottomrule
\end{tabular}
\end{table}

\paragraph{AMD MI325X throughput} \Cref{tab:amd} lists the six runs of \cref{fig:results}b, all on one node with eight
GPUs.

\begin{table}[h]
\centering
\caption{\nextron on one node with eight AMD Instinct MI325X GPUs. Packed length is the number of tokens in each
packed sequence (K $=$ 1,024). Dolci denotes subsets of \texttt{allenai/Dolci-Instruct-SFT} restricted to samples of
at most 8,192 tokens: 5,000 samples (5K), or 18,049 samples without tool calls (20K). MedCalc denotes
\texttt{abideen/medcalc-sft-2} (1,000 samples). MFU is against the 1,307.4 TFLOPS dense BF16 peak.}
\label{tab:amd}
\footnotesize
\setlength{\tabcolsep}{4pt}
\begin{tabular}{l l r l r r r}
\toprule
\tablehead{Model} & \tablehead{Data} & \tablehead{Packed} & \tablehead{Parallelism} & \tablehead{Tok/s/GPU} &
\tablehead{TF/GPU} & \tablehead{MFU} \\
\midrule
Qwen3.5-9B              & Dolci (5K)                   & 128K & data         & 10,978 & 595.7 & \best{45.6\%} \\
Qwen3.8-27B             & MedCalc                      &  64K & data         &  3,403 & 555.5 & 42.5\% \\
Muse-Glimmer-30B        & Dolci (20K)                  &  64K & data         &  3,342 & 536.1 & 41.0\% \\
Gemma-4-26B-A4B         & LongAlign-10k \citep{longalign} & 128K & data      & 11,097 & 387.8 & 29.7\% \\
Qwen4-35B-A3B           & Dolci (20K)                  & 128K & data         & 11,897 & 280.2 & 21.4\% \\
Qwen3.8-Flash-Next-180B & LongAlign-10k                & 160K & expert (8)   &  5,148 & 237 & 18.1\% \\
\bottomrule
\end{tabular}
\end{table}

\paragraph{GPU-agnostic comparison} The runs of \cref{fig:gpu} each use one node with eight GPUs and the data of
\cref{tab:amd}. The MI325X runs of \nextron are those of \cref{tab:amd}. The H200 runs of \nextron use one node with
eight H200 SXM GPUs with 2\,TB of host memory and data parallelism. The Megatron runs use the released weights, Megatron Core 0.22 and Megatron Bridge, which support these
models, and the fastest configuration that fits on the node, with full activation recomputation. On MI325X, under
ROCm, they use tensor parallelism 2 with sequence parallelism and data parallelism 4 on Qwen3.8-27B, and tensor
parallelism 2 with sequence parallelism and expert parallelism 8 on Gemma-4-26B-A4B. The attention kernels of the
ROCm Transformer Engine support head dimensions up to 256, so the global-attention layers of Gemma-4-26B-A4B, with
head dimension 512, use the Triton attention kernel of AMD's aiter library. On H200, the runs follow NVIDIA's recipe
settings (Transformer Engine cross-entropy fusion, overlapped gradient reduction and parameter gathering, fused
weight-gradient accumulation) with tensor parallelism 2, sequence parallelism and context parallelism 4 on
Qwen3.8-27B, and tensor parallelism 8 with sequence parallelism and expert parallelism 8 on Gemma-4-26B-A4B, where
the global-attention layers use PyTorch FlexAttention; smaller tensor-parallel degrees and selective recomputation run
out of the H200's 141\,GB. On Qwen3.8-Flash-Next-180B, with expert parallelism over the eight GPUs,
the expert optimizer states take about 180\,GB per GPU and the n-gram embedding table about 102\,GB per GPU, more
than the 256\,GB of an MI325X, let alone the 141\,GB of an H200, before any activation.

\paragraph{NVIDIA B300} The runs of \cref{fig:b300} use one node with eight NVIDIA B300 GPUs and the data of
\cref{tab:amd}: MedCalc for Qwen3.8-27B and LongAlign-10k for Gemma-4-26B-A4B and Qwen3.8-Flash-Next-180B. The
Megatron runs use Megatron Core and Megatron Bridge with the fastest configuration that fits on the node: tensor
parallelism 2 with sequence parallelism and full activation recomputation on Qwen3.8-27B, and tensor parallelism 8
with sequence parallelism, expert parallelism 8 and full activation recomputation on Gemma-4-26B-A4B, whose
attention layers use PyTorch FlexAttention. On Qwen3.8-Flash-Next-180B, Megatron fits only 32K-token sequences, with
tensor parallelism 8, sequence parallelism and expert parallelism 8, 75\% of the Adam states in host memory and the
n-gram embedding table frozen; Megatron Bridge does not support activation recomputation for this model, and
64K-token sequences run out of memory.

\paragraph{Scaling} In the weak-scaling runs of \cref{fig:results}c,d, the global batch grows with the number of
nodes, so that every GPU processes the same number of tokens per step. The 35B-A4B MoE model pre-trains on
8,192-token sequences with 393,216 tokens per GPU per step at every scale and updates its weights with Muon; its matrix multiplications run in FP8,
and its TFLOPS count FP8 and BF16 operations alike. This pre-training experiment is our production workload.
\Cref{tab:scaling} lists the
Qwen3.8-Flash-Next-180B runs.

\begin{table}[h]
\centering
\caption{Qwen3.8-Flash-Next-180B weak-scaling runs on H100 SXM GPUs.}
\label{tab:scaling}
\footnotesize
\begin{tabular}{l l}
\toprule
GPUs                      & 16, 32, 64 \\
Data                      & LongAlign-10k, 9,888 samples \\
Mean sample length        & 16.2K tokens \\
Maximum sequence length   & 65,536 \\
Tokens per GPU per step   & $\approx$96K (packed to 98,304) \\
Optimizer                 & Adam, constant learning rate $10^{-5}$ \\
Weight decay, clipping    & 0.1, none \\
Linear reference          & 16-GPU run \\
\bottomrule
\end{tabular}
\end{table}

\paragraph{Long context} \Cref{tab:longctx} lists the runs in \cref{fig:longctx}. Sequence is the number of tokens
in each training sequence (K $=$ 1,024; 1M $=$ 1,048,576); CP is the context-parallel degree. The 1M-token runs use
public long documents: the Qwen4-35B-A3B sequences concatenate documents from LongAlign-10k \citep{longalign}, and
the Kimi-K3.1-Pro sequences combine books and film scripts from NarrativeQA \citep{narrativeqa} with repository code,
issues and patches from SWE-bench \citep{swebench}. The 256K and 128K runs use the same 64 public-domain books from
PG-19 \citep{pg19}, each longer than three million characters. Each book is cut from its beginning to 261,856 or
130,784 tokens of the Qwen3.5 tokenizer and forms one conversation, an instruction to write out the book followed by
its text, so every token of the book enters the loss; each training sequence holds one such sample.

\begin{table}[h]
\centering
\caption{Long-context training runs on H100 SXM GPUs.}
\label{tab:longctx}
\footnotesize
\setlength{\tabcolsep}{4pt}
\input{tables/longctx.tex}
\end{table}

\paragraph{Online reinforcement learning} \Cref{tab:rl} lists the GRPO runs of \cref{fig:rl}.

\begin{table}[h]
\centering
\caption{GRPO with vLLM rollouts on H100 SXM GPUs: time per iteration, in seconds. Prompts are per
iteration, each with eight responses; response length is the mean and the maximum in tokens. The update throughput
counts prompt and response tokens on one GPU during the policy update. vLLM uses tensor parallelism within each node
and, for the four largest MoE models, expert parallelism across nodes. DeepSeek-V4.1-Flash keeps the Engram tables of
two layers frozen.}
\label{tab:rl}
\small
\setlength{\tabcolsep}{4.2pt}
\input{tables/rl_iter.tex}
\end{table}

%% file: tables/longctx.tex
\begin{tabular}{l r c r r r r r}
\toprule
\tablehead{Model} & \tablehead{Sequence} & \tablehead{GPUs} & \tablehead{CP} & \tablehead{s/step} & \tablehead{Tok/s/GPU} & \tablehead{TF/GPU} & \tablehead{MFU} \\
\midrule
Kimi-K3.1-Pro & 1M & 28$\times$8 & 32 & 79.0 & 415 & 310 & 31.4\% \\
Qwen4-35B-A3B & 1M & 1$\times$8 & 8 & 21.4 & 5,504 & 128.7 & 13.0\% \\
Qwen3.8-27B & 256K & 1$\times$8 & 4 & 49.1 & 1,333 & 422.8 & 42.7\% \\
Gemma-4-26B-A4B & 256K & 1$\times$8 & 2 & 59.8 & 2,191 & 203.7 & 20.6\% \\
Nemotron-3-Super-120B & 256K & 2$\times$8 & 4 & 24.6 & 2,661 & 344.6 & 34.8\% \\
Qwen3.8-Flash-Next-180B & 256K & 2$\times$8 & 4 & 25.3 & 2,593 & 111.1 & 11.2\% \\
MiniMax-M3.1-Flash & 256K & 4$\times$8 & 8 & 22.2 & 1,475 & 258.0 & 26.1\% \\
Muse-Glimmer-30B & 128K & 1$\times$8 & 2 & 28.5 & 2,302 & 490.1 & 49.5\% \\
\bottomrule
\end{tabular}

%% file: tables/rl_iter.tex
\begin{tabular}{l r r r r r r r r}
\toprule
\tablehead{Model} & \tablehead{GPUs} & \tablehead{Prompts} & \tablehead{Resp. len} & \tablehead{Gen.} & \tablehead{Sync} & \tablehead{Update} & \tablehead{Iteration} & \tablehead{Update tok/s/GPU} \\
\midrule
Gemma-4-26B-A4B & 8 & 64$\times$8 & 1,391 / 2,048 & 27.7 & 2.1 & 13.7 & 48.5 & 7,110 \\
Qwen3.8-27B & 8 & 128$\times$8 & 996 / 1,024 & 51.5 & 4.8 & 51.9 & 115.4 & 2,782 \\
Muse-Glimmer-30B & 8 & 64$\times$8 & 1,700 / 2,048 & 37.0 & 4.2 & 44.7 & 92.2 & 2,652 \\
Nemotron-3-Super-120B & 32 & 320$\times$8 & 956 / 1,024 & 37.9 & 3.3 & 23.8 & 68.3 & 3,641 \\
MiMo-V2.6-Flash & 32 & 224$\times$8 & 838 / 1,024 & 67.0 & 6.7 & 19.3 & 96.5 & 2,713 \\
GLM-5.3-Flash & 48 & 336$\times$8 & 958 / 1,024 & 87.4 & 3.0 & 27.6 & 123.4 & 2,444 \\
MiniMax-M3.1-Flash & 64 & 384$\times$8 & 937 / 1,024 & 157.2 & 3.6 & 26.9 & 192.4 & 2,253 \\
DeepSeek-V4.1-Flash & 96 & 768$\times$8 & 885 / 1,024 & 168.6 & 2.3 & 33.5 & 210.0 & 1,851 \\
\bottomrule
\end{tabular}

%% file: sections/app_baselines.tex
\FloatBarrier
\section{Same-model baselines}
\label{app:baselines}

\Cref{tab:mb} lists every run of \cref{fig:compare}.

\paragraph{Megatron Bridge} \Cref{tab:baselines} lists every full-parameter H100 training run on NVIDIA's Megatron
Bridge model pages for the models of \cref{tab:main} \citep{mbgemma4,mbmuse,mbnemotron3super,mbqwen38}, with the
conditions each page states; $^\ast$ marks the run used in \cref{fig:compare}. ``n/s'' means not stated. The global
batch is 32 sequences in the Qwen3.8-27B and Gemma-4-26B-A4B runs, 192 in the Muse-Glimmer-30B benchmark and 1,280 in
the Nemotron-3-Super-120B benchmark; the step time of 27.59\,s and the throughput of the Nemotron-3-Super-120B
benchmark give 5.24M tokens per step, 1,280 sequences of 4,096 tokens. The
Muse-Glimmer-30B long-context run reports 1,442 tokens/s but 16.1 TFLOPS per GPU, which implies 11 GFLOPs per token,
against about 165 for the other Muse-Glimmer-30B runs; one of its two values is likely misreported, and we use only
its token rate, as the most favorable BF16 value for Megatron Bridge.

\paragraph{Megatron Core and DeepSpeed ZeRO-3} These values are taken from our prior benchmarking experiments \citep{nextronblog}: two
nodes of eight H100 SXM GPUs, ms-swift as the frontend \citep{msswift}, a multimodal SFT mix of LongAlign-10k,
FineVision and LLaVA-Video-178K \citep{longalign,finevision,llavavideo} with sequences of up to 32,768 tokens, BF16,
learning rate $10^{-5}$ with cosine decay and 3\% warmup, weight decay 0.1 and an effective batch of 256 samples.
DeepSpeed runs ZeRO stage 3, as the lower stages run out of memory.

\paragraph{Pre-training cost projections} In \cref{fig:cost}a, Megatron Bridge costs use NVIDIA's published BF16
throughput on the MoE model closest in size \citep{mbmodels}: Qwen3.6-35B-A3B (H100) for Qwen4-35B-A3B,
Nemotron-3-Ultra-550B (GB200) for MiMo-V2.6-Flash, GLM-5.3-Flash and MiniMax-M3.1-Flash, and GLM-5.2-744B (GB200) for
Kimi-K3.1-Pro. In \cref{fig:cost}b, the Olmo-3-7B baseline uses OLMo-core's reported 7,700 tokens per second per GPU
\citep{olmo3}, the 35B-A4B MoE baseline uses NVIDIA's published H100 throughput on Qwen3.6-35B-A3B \citep{mbqwen36},
and GPU-hours are computed as training tokens divided by each system's tokens per second per GPU.

\paragraph{Long samples} \Cref{tab:mbla} repeats the comparison with \nextron trained on 2,000 LongAlign-10k samples
\citep{longalign}, with mean lengths of 12.5K to 14.7K tokens against 661 to 1,534 in \cref{tab:mb}; the baselines
are unchanged. On these long samples \nextron remains faster on every model and against every system, by 1.07$\times$ to 22.9$\times$.

\begin{table}[h]
\centering
\caption{\nextron against other systems on the same models (H100 SXM). Speedup is the ratio of tokens per second per
GPU. TFLOPS are as each source reports them.}
\label{tab:mb}
\footnotesize
\setlength{\tabcolsep}{3.6pt}
\input{tables/mb_same.tex}
\end{table}

\begin{table}[h]
\centering
\caption{\nextron on LongAlign-10k samples against the same baselines (H100 SXM). Speedup is the ratio of tokens
per second per GPU.}
\label{tab:mbla}
\footnotesize
\setlength{\tabcolsep}{3.6pt}
\input{tables/mb_longalign.tex}
\end{table}

\begin{table}[h]
\centering
\caption{Megatron Bridge full-parameter training runs on H100 SXM, as published on NVIDIA's model pages. Results are
per GPU; TF denotes TFLOPS. The Gemma-4-26B-A4B and Muse-Glimmer-30B runs keep the vision encoder frozen; the
Gemma-4-26B-A4B run uses full activation recomputation.}
\label{tab:baselines}
\footnotesize
\setlength{\tabcolsep}{2.8pt}
\input{tables/mb_rows.tex}
\end{table}

%% file: tables/mb_same.tex
\begin{tabular}{l l l r l r r r}
\toprule
\tablehead{Model} & \tablehead{System} & \tablehead{Source} & \tablehead{GPUs} & \tablehead{Precision} & \tablehead{Tok/s/GPU} & \tablehead{TF/GPU} & \tablehead{Speedup} \\
\midrule
\multirow{4}{*}{Qwen3.8-27B} & \cellcolor{PhysionHighlight}\nextron & \cellcolor{PhysionHighlight}this report & \cellcolor{PhysionHighlight}8 & \cellcolor{PhysionHighlight}BF16 & \cellcolor{PhysionHighlight}\best{2,884} & \cellcolor{PhysionHighlight}472.1 & \cellcolor{PhysionHighlight}-- \\
  & Megatron Bridge & NVIDIA \citep{mbqwen38} & 16 & BF16 & 1,784 & 299.6 & 1.62$\times$ \\
  & Megatron Core & measured \citep{nextronblog} & 16 & BF16 & 860 & 136.0 & 3.35$\times$ \\
  & DeepSpeed ZeRO-3 & measured \citep{nextronblog} & 16 & BF16 & 579 & 92.0 & 4.98$\times$ \\
\midrule
\multirow{4}{*}{Gemma-4-26B-A4B} & \cellcolor{PhysionHighlight}\nextron & \cellcolor{PhysionHighlight}this report & \cellcolor{PhysionHighlight}8 & \cellcolor{PhysionHighlight}BF16 & \cellcolor{PhysionHighlight}\best{6,805} & \cellcolor{PhysionHighlight}237.5 & \cellcolor{PhysionHighlight}-- \\
  & Megatron Bridge & NVIDIA \citep{mbgemma4} & 8 & BF16 & 1,028 & 32.2 & 6.6$\times$ \\
  & Megatron Core & measured \citep{nextronblog} & 16 & BF16 & 999 & 26.2 & 6.8$\times$ \\
  & DeepSpeed ZeRO-3 & measured \citep{nextronblog} & 16 & BF16 & 318 & 8.3 & 21.4$\times$ \\
\midrule
\multirow{2}{*}{Muse-Glimmer-30B} & \cellcolor{PhysionHighlight}\nextron & \cellcolor{PhysionHighlight}this report & \cellcolor{PhysionHighlight}8 & \cellcolor{PhysionHighlight}BF16 & \cellcolor{PhysionHighlight}\best{2,954} & \cellcolor{PhysionHighlight}497.6 & \cellcolor{PhysionHighlight}-- \\
  & Megatron Bridge & NVIDIA \citep{mbmuse} & 32 & BF16, FP8 GEMMs & 2,622 & 428.2 & 1.13$\times$ \\
\midrule
\multirow{2}{*}{Nemotron-3-Super-120B} & \cellcolor{PhysionHighlight}\nextron & \cellcolor{PhysionHighlight}this report & \cellcolor{PhysionHighlight}16 & \cellcolor{PhysionHighlight}BF16 & \cellcolor{PhysionHighlight}\best{4,046} & \cellcolor{PhysionHighlight}316.5 & \cellcolor{PhysionHighlight}-- \\
  & Megatron Bridge & NVIDIA \citep{mbnemotron3super} & 64 & BF16 & 2,969 & 248.6 & 1.36$\times$ \\
\bottomrule
\end{tabular}

%% file: tables/mb_longalign.tex
\begin{tabular}{l l l r l r r}
\toprule
\tablehead{Model} & \tablehead{System} & \tablehead{Source} & \tablehead{GPUs} & \tablehead{Precision} & \tablehead{Tok/s/GPU} & \tablehead{Speedup} \\
\midrule
\multirow{4}{*}{Qwen3.8-27B} & \cellcolor{PhysionHighlight}\nextron & \cellcolor{PhysionHighlight}this report & \cellcolor{PhysionHighlight}8 & \cellcolor{PhysionHighlight}BF16 & \cellcolor{PhysionHighlight}\best{2,702} & \cellcolor{PhysionHighlight}-- \\
  & Megatron Bridge & NVIDIA \citep{mbqwen38} & 16 & BF16 & 1,784 & 1.51$\times$ \\
  & Megatron Core & measured \citep{nextronblog} & 16 & BF16 & 860 & 3.14$\times$ \\
  & DeepSpeed ZeRO-3 & measured \citep{nextronblog} & 16 & BF16 & 579 & 4.67$\times$ \\
\midrule
\multirow{4}{*}{Gemma-4-26B-A4B} & \cellcolor{PhysionHighlight}\nextron & \cellcolor{PhysionHighlight}this report & \cellcolor{PhysionHighlight}8 & \cellcolor{PhysionHighlight}BF16 & \cellcolor{PhysionHighlight}\best{7,278} & \cellcolor{PhysionHighlight}-- \\
  & Megatron Bridge & NVIDIA \citep{mbgemma4} & 8 & BF16 & 1,028 & 7.1$\times$ \\
  & Megatron Core & measured \citep{nextronblog} & 16 & BF16 & 999 & 7.3$\times$ \\
  & DeepSpeed ZeRO-3 & measured \citep{nextronblog} & 16 & BF16 & 318 & 22.9$\times$ \\
\midrule
\multirow{3}{*}{Muse-Glimmer-30B} & \cellcolor{PhysionHighlight}\nextron & \cellcolor{PhysionHighlight}this report & \cellcolor{PhysionHighlight}8 & \cellcolor{PhysionHighlight}BF16 & \cellcolor{PhysionHighlight}\best{2,818} & \cellcolor{PhysionHighlight}-- \\
  & Megatron Bridge & NVIDIA \citep{mbmuse} & 32 & BF16, FP8 GEMMs & 2,622 & 1.07$\times$ \\
  & Megatron Bridge & NVIDIA \citep{mbmuse} & 32 & BF16 & 1,442 & 1.95$\times$ \\
\midrule
\multirow{2}{*}{Nemotron-3-Super-120B} & \cellcolor{PhysionHighlight}\nextron & \cellcolor{PhysionHighlight}this report & \cellcolor{PhysionHighlight}16 & \cellcolor{PhysionHighlight}BF16 & \cellcolor{PhysionHighlight}\best{3,299} & \cellcolor{PhysionHighlight}-- \\
  & Megatron Bridge & NVIDIA \citep{mbnemotron3super} & 64 & BF16 & 2,969 & 1.11$\times$ \\
\bottomrule
\end{tabular}

%% file: tables/mb_rows.tex
\begin{tabular}{l l r l r l l r r}
\toprule
\tablehead{Model} & \tablehead{Run} & \tablehead{GPUs} & \tablehead{Parallelism} & \tablehead{Seq.} & \tablehead{Precision} & \tablehead{Data, steps} & \tablehead{Tok/s/GPU} & \tablehead{TF/GPU} \\
\midrule
Qwen3.8-27B & Benchmark$^\ast$ & 16 & TP4 PP4 & 4,096 & BF16 & mock, 20 & 1,784.2 & 299.6 \\
\midrule
Muse-Glimmer-30B & Benchmark$^\ast$ & 32 & TP4 PP4 CP2 & 4,096 & BF16, FP8 GEMMs & mock, 50 & 2,622.0 & 428.2 \\
 & Long context & 32 & PP4 CP2 & 8,192 & BF16 & n/s, 100 & 1,442.3 & 16.1 \\
 & Pretrain & 32 & TP4 PP4 DP2 & 4,096 & BF16 & CORD-v2, 100 & 1,236.6 & 205.6 \\
 & SFT & 32 & TP8 PP2 DP2 & n/s & BF16 & CORD-v2, 100 & 560.6 & 94.0 \\
\midrule
Gemma-4-26B-A4B & SFT$^\ast$ & 8 & TP4 EP8 & 4,096 & BF16 & CORD-v2, 10 & 1,028.1 & 32.2 \\
\midrule
Nemotron-3-Super-120B & Benchmark$^\ast$ & 64 & PP2 EP32 & n/s & BF16 & mock, 50 & 2,969.3 & 248.6 \\
 & Pretrain & 64 & PP2 EP32 & n/s & BF16 & RP2, 100 & 2,789.4 & 236.3 \\
 & Long context & 16 & PP8 CP2 EP2 & 32,768 & BF16 & packed, 10 & 33.3 & 6.9 \\
\bottomrule
\end{tabular}

%% file: main.bbl
\begin{thebibliography}{57}
\providecommand{\natexlab}[1]{#1}
\providecommand{\url}[1]{\texttt{#1}}
\expandafter\ifx\csname urlstyle\endcsname\relax
  \providecommand{\doi}[1]{doi: #1}\else
  \providecommand{\doi}{doi: \begingroup \urlstyle{rm}\Url}\fi

\bibitem[{Allen Institute for AI}(2025)]{dolci}
{Allen Institute for AI}.
\newblock {Dolci-Instruct-SFT}.
\newblock \url{https://huggingface.co/datasets/allenai/Dolci-Instruct-SFT}, 2025.

\bibitem[{AMD}(2024)]{mi325x}
{AMD}.
\newblock {AMD Instinct MI325X Accelerator}.
\newblock \url{https://www.amd.com/en/products/accelerators/instinct/mi300/mi325x.html}, 2024.

\bibitem[{American Compute}(2026)]{amcompute}
{American Compute}.
\newblock {GPU} cloud price comparison.
\newblock \url{https://www.amcompute.com/gpu-cloud-prices}, 2026.
\newblock Updated December 2026.

\bibitem[{Artificial Analysis}(2026)]{aaindex}
{Artificial Analysis}.
\newblock {Artificial Analysis Intelligence Index} v5.0.2.
\newblock \url{https://artificialanalysis.ai/methodology/intelligence-benchmarking}, 2026.

\bibitem[Bai et~al.(2024)Bai, Lv, Zhang, He, Qi, Hou, Tang, Dong, and Li]{longalign}
Yushi Bai, Xin Lv, Jiajie Zhang, Yuze He, Ji~Qi, Lei Hou, Jie Tang, Yuxiao Dong, and Juanzi Li.
\newblock {LongAlign}: A recipe for long context alignment of large language models.
\newblock \emph{arXiv preprint arXiv:2401.18058}, 2024.

\bibitem[Feng et~al.(2025)]{videor1}
Kaituo Feng et~al.
\newblock {Video-R1}: Reinforcing video reasoning in {MLLMs}.
\newblock \emph{arXiv preprint arXiv:2503.21776}, 2025.

\bibitem[Grattafiori et~al.(2024)Grattafiori, Dubey, et~al.]{llama3}
Aaron Grattafiori, Abhimanyu Dubey, et~al.
\newblock The {Llama} 3 herd of models.
\newblock \emph{arXiv preprint arXiv:2407.21783}, 2024.

\bibitem[He et~al.(2022)He, Zhai, Antunes, Wang, Luo, Shi, and Li]{fastermoe}
Jiaao He, Jidong Zhai, Tiago Antunes, Haojie Wang, Fuwen Luo, Shangfeng Shi, and Qin Li.
\newblock {FasterMoE}: Modeling and optimizing training of large-scale dynamic pre-trained models.
\newblock In \emph{Proceedings of the 27th ACM SIGPLAN Symposium on Principles and Practice of Parallel Programming (PPoPP)}, 2022.

\bibitem[Jimenez et~al.(2024)Jimenez, Yang, Wettig, Yao, Pei, Press, and Narasimhan]{swebench}
Carlos~E. Jimenez, John Yang, Alexander Wettig, Shunyu Yao, Kexin Pei, Ofir Press, and Karthik Narasimhan.
\newblock {SWE-bench}: Can language models resolve real-world {GitHub} issues?
\newblock In \emph{International Conference on Learning Representations (ICLR)}, 2024.

\bibitem[Jordan et~al.(2024)Jordan, Jin, Boza, You, Cesista, Newhouse, and Bernstein]{muon}
Keller Jordan, Yuchen Jin, Vlado Boza, Jiacheng You, Franz Cesista, Laker Newhouse, and Jeremy Bernstein.
\newblock Muon: An optimizer for hidden layers in neural networks.
\newblock \url{https://kellerjordan.github.io/posts/muon/}, 2024.

\bibitem[Ko{\v{c}}isk{\'y} et~al.(2018)Ko{\v{c}}isk{\'y}, Schwarz, Blunsom, Dyer, Hermann, Melis, and Grefenstette]{narrativeqa}
Tom{\'a}{\v{s}} Ko{\v{c}}isk{\'y}, Jonathan Schwarz, Phil Blunsom, Chris Dyer, Karl~Moritz Hermann, G{\'a}bor Melis, and Edward Grefenstette.
\newblock The {NarrativeQA} reading comprehension challenge.
\newblock \emph{Transactions of the Association for Computational Linguistics}, 6:\penalty0 317--328, 2018.

\bibitem[Kwon et~al.(2023)Kwon, Li, Zhuang, Sheng, Zheng, Yu, Gonzalez, Zhang, and Stoica]{vllm}
Woosuk Kwon, Zhuohan Li, Siyuan Zhuang, Ying Sheng, Lianmin Zheng, Cody~Hao Yu, Joseph~E. Gonzalez, Hao Zhang, and Ion Stoica.
\newblock Efficient memory management for large language model serving with {PagedAttention}.
\newblock In \emph{Proceedings of the 29th Symposium on Operating Systems Principles (SOSP)}, 2023.
\newblock arXiv:2309.06180.

\bibitem[Lambert et~al.(2024)Lambert, Morrison, Pyatkin, et~al.]{tulu3}
Nathan Lambert, Jacob Morrison, Valentina Pyatkin, et~al.
\newblock {T\"ulu} 3: Pushing frontiers in open language model post-training.
\newblock \emph{arXiv preprint arXiv:2411.15124}, 2024.

\bibitem[Lepikhin et~al.(2021)Lepikhin, Lee, Xu, Chen, Firat, Huang, Krikun, Shazeer, and Chen]{gshard}
Dmitry Lepikhin, HyoukJoong Lee, Yuanzhong Xu, Dehao Chen, Orhan Firat, Yanping Huang, Maxim Krikun, Noam Shazeer, and Zhifeng Chen.
\newblock {GShard}: Scaling giant models with conditional computation and automatic sharding.
\newblock In \emph{International Conference on Learning Representations (ICLR)}, 2021.
\newblock arXiv:2006.16668.

\bibitem[Liang et~al.(2024)Liang, Liu, et~al.]{torchtitan}
Wanchao Liang, Tianyu Liu, et~al.
\newblock {TorchTitan}: One-stop {PyTorch} native solution for production ready {LLM} pre-training.
\newblock \emph{arXiv preprint arXiv:2410.06511}, 2024.

\bibitem[Liu et~al.(2025{\natexlab{a}})Liu, Yan, Yao, et~al.]{moefolding}
Dennis Liu, Zijie Yan, Xin Yao, et~al.
\newblock {MoE} parallel folding: Heterogeneous parallelism mappings for efficient large-scale {MoE} model training with {Megatron Core}.
\newblock \emph{arXiv preprint arXiv:2504.14960}, 2025{\natexlab{a}}.

\bibitem[Liu et~al.(2025{\natexlab{b}})Liu, Su, Yao, Jiang, Lai, et~al.]{moonlight}
Jingyuan Liu, Jianlin Su, Xingcheng Yao, Zhejun Jiang, Guokun Lai, et~al.
\newblock Muon is scalable for {LLM} training.
\newblock \emph{arXiv preprint arXiv:2502.16982}, 2025{\natexlab{b}}.

\bibitem[Loshchilov and Hutter(2019)]{adamw}
Ilya Loshchilov and Frank Hutter.
\newblock Decoupled weight decay regularization.
\newblock In \emph{International Conference on Learning Representations (ICLR)}, 2019.

\bibitem[Mattson et~al.(2020)Mattson, Cheng, Diamos, Coleman, Micikevicius, et~al.]{mlperf}
Peter Mattson, Christine Cheng, Gregory Diamos, Cody Coleman, Paulius Micikevicius, et~al.
\newblock {MLPerf} training benchmark.
\newblock In \emph{Proceedings of Machine Learning and Systems (MLSys)}, 2020.

\bibitem[Micikevicius et~al.(2018)Micikevicius, Narang, Alben, Diamos, Elsen, Garcia, Ginsburg, Houston, Kuchaiev, Venkatesh, and Wu]{mixedprecision}
Paulius Micikevicius, Sharan Narang, Jonah Alben, Gregory Diamos, Erich Elsen, David Garcia, Boris Ginsburg, Michael Houston, Oleksii Kuchaiev, Ganesh Venkatesh, and Hao Wu.
\newblock Mixed precision training.
\newblock In \emph{International Conference on Learning Representations (ICLR)}, 2018.
\newblock arXiv:1710.03740.

\bibitem[Micikevicius et~al.(2022)Micikevicius, Stosic, Burgess, Cornea, Dubey, et~al.]{fp8formats}
Paulius Micikevicius, Dusan Stosic, Neil Burgess, Marius Cornea, Pradeep Dubey, et~al.
\newblock {FP8} formats for deep learning.
\newblock \emph{arXiv preprint arXiv:2209.05433}, 2022.

\bibitem[{MosaicML}(2024)]{llmfoundry}
{MosaicML}.
\newblock {LLM Foundry} training throughput benchmarks.
\newblock \url{https://github.com/mosaicml/llm-foundry/blob/main/scripts/train/benchmarking/README.md}, 2024.

\bibitem[Narayanan et~al.(2021)Narayanan, Shoeybi, Casper, LeGresley, Patwary, Korthikanti, Vainbrand, Kashinkunti, Bernauer, Catanzaro, Phanishayee, and Zaharia]{megatronlm2}
Deepak Narayanan, Mohammad Shoeybi, Jared Casper, Patrick LeGresley, Mostofa Patwary, Vijay Korthikanti, Dmitri Vainbrand, Prethvi Kashinkunti, Julie Bernauer, Bryan Catanzaro, Amar Phanishayee, and Matei Zaharia.
\newblock Efficient large-scale language model training on {GPU} clusters using {Megatron-LM}.
\newblock In \emph{SC21: International Conference for High Performance Computing, Networking, Storage and Analysis}, 2021.
\newblock arXiv:2104.04473.

\bibitem[{NVIDIA}(2023)]{h100}
{NVIDIA}.
\newblock {NVIDIA H100 Tensor Core GPU}.
\newblock \url{https://www.nvidia.com/en-us/data-center/h100/}, 2023.

\bibitem[{NVIDIA}(2024{\natexlab{a}})]{h200}
{NVIDIA}.
\newblock {NVIDIA H200 GPU}.
\newblock \url{https://www.nvidia.com/en-us/data-center/h200/}, 2024{\natexlab{a}}.

\bibitem[{NVIDIA}(2024{\natexlab{b}})]{nemotron4}
{NVIDIA}.
\newblock {Nemotron-4} 340{B} technical report.
\newblock \emph{arXiv preprint arXiv:2406.11704}, 2024{\natexlab{b}}.

\bibitem[{NVIDIA}(2025)]{hgxb300}
{NVIDIA}.
\newblock {NVIDIA HGX Platform}.
\newblock \url{https://www.nvidia.com/en-us/data-center/hgx/}, 2025.

\bibitem[{NVIDIA}(2026{\natexlab{a}})]{mbgemma4}
{NVIDIA}.
\newblock {Megatron Bridge} model documentation: {Gemma 4 VL}.
\newblock \url{https://docs.nvidia.com/nemo/megatron-bridge/latest/models/gemma/gemma4-vl.html}, 2026{\natexlab{a}}.

\bibitem[{NVIDIA}(2026{\natexlab{b}})]{mbmodels}
{NVIDIA}.
\newblock {Megatron Bridge} documentation: Supported models.
\newblock \url{https://docs.nvidia.com/nemo/megatron-bridge/latest/index.html#supported-models}, 2026{\natexlab{b}}.

\bibitem[{NVIDIA}(2026{\natexlab{c}})]{mbmuse}
{NVIDIA}.
\newblock {Megatron Bridge} model documentation: {Muse Glimmer 30B}.
\newblock \url{https://docs.nvidia.com/nemo/megatron-bridge/latest/models/muse_glimmer/muse-glimmer.html}, 2026{\natexlab{c}}.

\bibitem[{NVIDIA}(2026{\natexlab{d}})]{mbnemotron3super}
{NVIDIA}.
\newblock {Megatron Bridge} model documentation: {Nemotron 3 Super}.
\newblock \url{https://docs.nvidia.com/nemo/megatron-bridge/latest/models/nemotron/nemotron3-super.html}, 2026{\natexlab{d}}.

\bibitem[{NVIDIA}(2026{\natexlab{e}})]{mbqwen36}
{NVIDIA}.
\newblock {Megatron Bridge} model documentation: {Qwen3.6-35B-A3B}.
\newblock \url{https://docs.nvidia.com/nemo/megatron-bridge/latest/models/qwen/qwen3.6-35b-a3b.html}, 2026{\natexlab{e}}.

\bibitem[{NVIDIA}(2026{\natexlab{f}})]{mbqwen38}
{NVIDIA}.
\newblock {Megatron Bridge} model documentation: {Qwen3.8-27B}.
\newblock \url{https://docs.nvidia.com/nemo/megatron-bridge/latest/models/qwen/qwen3.8-27b.html}, 2026{\natexlab{f}}.

\bibitem[{NVIDIA}(2026{\natexlab{g}})]{megatronbridge}
{NVIDIA}.
\newblock {Megatron Bridge} performance summary, {NeMo} container 26.04.
\newblock \url{https://docs.nvidia.com/nemo/megatron-bridge/0.4.0/performance-summary.html}, 2026{\natexlab{g}}.

\bibitem[{NVIDIA}(2026{\natexlab{h}})]{megatroncore}
{NVIDIA}.
\newblock {NVIDIA Megatron Core}.
\newblock \url{https://developer.nvidia.com/megatron-core}, 2026{\natexlab{h}}.

\bibitem[{OpenAI}(2025)]{gptoss}
{OpenAI}.
\newblock gpt-oss-120b \& gpt-oss-20b model card.
\newblock \emph{arXiv preprint arXiv:2508.10925}, 2025.

\bibitem[{Physion Labs}(2026{\natexlab{a}})]{nexcloud}
{Physion Labs}.
\newblock {NexCloud}: World's most advanced {AI} training and inference platform.
\newblock \url{https://physionlabs.ai/nexcloud}, 2026{\natexlab{a}}.

\bibitem[{Physion Labs}(2026{\natexlab{b}})]{nextronblog}
{Physion Labs}.
\newblock {NexTron}: The training engine powering frontier {AI}.
\newblock \url{https://physionlabs.ai/blog/nextron}, 2026{\natexlab{b}}.

\bibitem[{RadixArk}(2025)]{miles}
{RadixArk}.
\newblock Miles: Enterprise-grade reinforcement learning for large-scale model post-training.
\newblock \url{https://github.com/radixark/miles}, 2025.

\bibitem[Rae et~al.(2020)Rae, Potapenko, Jayakumar, Hillier, and Lillicrap]{pg19}
Jack~W. Rae, Anna Potapenko, Siddhant~M. Jayakumar, Chloe Hillier, and Timothy~P. Lillicrap.
\newblock Compressive transformers for long-range sequence modelling.
\newblock In \emph{International Conference on Learning Representations (ICLR)}, 2020.

\bibitem[Raffel et~al.(2020)Raffel, Shazeer, Roberts, Lee, Narang, Matena, Zhou, Li, and Liu]{c4}
Colin Raffel, Noam Shazeer, Adam Roberts, Katherine Lee, Sharan Narang, Michael Matena, Yanqi Zhou, Wei Li, and Peter~J. Liu.
\newblock Exploring the limits of transfer learning with a unified text-to-text transformer.
\newblock \emph{Journal of Machine Learning Research}, 21\penalty0 (140):\penalty0 1--67, 2020.

\bibitem[Rajbhandari et~al.(2020)Rajbhandari, Rasley, Ruwase, and He]{zero}
Samyam Rajbhandari, Jeff Rasley, Olatunji Ruwase, and Yuxiong He.
\newblock {ZeRO}: Memory optimizations toward training trillion parameter models.
\newblock In \emph{SC20: International Conference for High Performance Computing, Networking, Storage and Analysis}, 2020.
\newblock arXiv:1910.02054.

\bibitem[Ren et~al.(2021)Ren, Rajbhandari, Aminabadi, Ruwase, Yang, Zhang, Li, and He]{zerooffload}
Jie Ren, Samyam Rajbhandari, Reza~Yazdani Aminabadi, Olatunji Ruwase, Shuangyan Yang, Minjia Zhang, Dong Li, and Yuxiong He.
\newblock {ZeRO-Offload}: Democratizing billion-scale model training.
\newblock In \emph{USENIX Annual Technical Conference (USENIX ATC 21)}, 2021.
\newblock arXiv:2101.06840.

\bibitem[Shao et~al.(2024)Shao, Wang, Zhu, Xu, Song, Bi, Zhang, Zhang, Li, Wu, and Guo]{grpo}
Zhihong Shao, Peiyi Wang, Qihao Zhu, Runxin Xu, Junxiao Song, Xiao Bi, Haowei Zhang, Mingchuan Zhang, Y.~K. Li, Y.~Wu, and Daya Guo.
\newblock {DeepSeekMath}: Pushing the limits of mathematical reasoning in open language models.
\newblock \emph{arXiv preprint arXiv:2402.03300}, 2024.

\bibitem[Sheng et~al.(2025)Sheng, Zhang, Ye, Wu, Zhang, Zhang, Peng, Lin, and Wu]{verl}
Guangming Sheng, Chi Zhang, Zilingfeng Ye, Xibin Wu, Wang Zhang, Ru~Zhang, Yanghua Peng, Haibin Lin, and Chuan Wu.
\newblock {HybridFlow}: A flexible and efficient {RLHF} framework.
\newblock In \emph{Proceedings of the Twentieth European Conference on Computer Systems (EuroSys)}, 2025.
\newblock arXiv:2409.19256.

\bibitem[Shoeybi et~al.(2019)Shoeybi, Patwary, Puri, LeGresley, Casper, and Catanzaro]{megatronlm}
Mohammad Shoeybi, Mostofa Patwary, Raul Puri, Patrick LeGresley, Jared Casper, and Bryan Catanzaro.
\newblock {Megatron-LM}: Training multi-billion parameter language models using model parallelism.
\newblock \emph{arXiv preprint arXiv:1909.08053}, 2019.

\bibitem[{Team Olmo} et~al.(2025){Team Olmo}, Ettinger, Bertsch, Kuehl, Graham, et~al.]{olmo3}
{Team Olmo}, Allyson Ettinger, Amanda Bertsch, Bailey Kuehl, David Graham, et~al.
\newblock {Olmo 3}.
\newblock \emph{arXiv preprint arXiv:2512.13961}, 2025.

\bibitem[Wang et~al.(2025)]{virl}
Haozhe Wang et~al.
\newblock {VL-Rethinker}: Incentivizing self-reflection of vision-language models with reinforcement learning.
\newblock \emph{arXiv preprint arXiv:2504.08837}, 2025.

\bibitem[Wiedmann et~al.(2025)]{finevision}
Luis Wiedmann et~al.
\newblock {FineVision}: Open data is all you need.
\newblock \emph{arXiv preprint arXiv:2510.17269}, 2025.

\bibitem[Yan et~al.(2026)]{mcoremoe}
Zijie Yan et~al.
\newblock Scalable training of mixture-of-experts models with {Megatron Core}.
\newblock \emph{arXiv preprint arXiv:2603.07685}, 2026.
\newblock Technical report.

\bibitem[Yu et~al.(2025)]{dapo}
Qiying Yu et~al.
\newblock {DAPO}: An open-source {LLM} reinforcement learning system at scale.
\newblock \emph{arXiv preprint arXiv:2503.14476}, 2025.

\bibitem[Yuan et~al.(2026)Yuan, Sun, Sun, and Ye]{megatrain}
Zhengqing Yuan, Hanchi Sun, Lichao Sun, and Yanfang Ye.
\newblock {MegaTrain}: Full precision training of 100b+ parameter large language models on a single {GPU}.
\newblock \emph{arXiv preprint arXiv:2604.05091}, 2026.

\bibitem[Zamirai et~al.(2020)Zamirai, Zhang, Aberger, and De~Sa]{bf16revisit}
Pedram Zamirai, Jian Zhang, Christopher~R. Aberger, and Christopher De~Sa.
\newblock Revisiting {BFloat16} training.
\newblock \emph{arXiv preprint arXiv:2010.06192}, 2020.

\bibitem[Zhang et~al.(2024)]{llavavideo}
Yuanhan Zhang et~al.
\newblock {LLaVA-Video}: Video instruction tuning with synthetic data.
\newblock \emph{arXiv preprint arXiv:2410.02713}, 2024.

\bibitem[Zhao et~al.(2023)Zhao, Gu, Varma, Luo, Huang, Xu, Wright, Shojanazeri, Ott, Shleifer, et~al.]{fsdp}
Yanli Zhao, Andrew Gu, Rohan Varma, Liang Luo, Chien-Chin Huang, Min Xu, Less Wright, Hamid Shojanazeri, Myle Ott, Sam Shleifer, et~al.
\newblock {PyTorch FSDP}: Experiences on scaling fully sharded data parallel.
\newblock \emph{Proceedings of the VLDB Endowment}, 16\penalty0 (12), 2023.
\newblock arXiv:2304.11277.

\bibitem[Zhao et~al.(2024)Zhao, Huang, Hu, et~al.]{msswift}
Yuze Zhao, Jintao Huang, Jinghan Hu, et~al.
\newblock {SWIFT}: A scalable lightweight infrastructure for fine-tuning.
\newblock \emph{arXiv preprint arXiv:2408.05517}, 2024.

\bibitem[Zheng et~al.(2024)Zheng, Yin, Xie, Sun, Huang, Yu, Cao, Kozyrakis, Stoica, Gonzalez, Barrett, and Sheng]{sglang}
Lianmin Zheng, Liangsheng Yin, Zhiqiang Xie, Chuyue Sun, Jeff Huang, Cody~Hao Yu, Shiyi Cao, Christos Kozyrakis, Ion Stoica, Joseph~E. Gonzalez, Clark Barrett, and Ying Sheng.
\newblock {SGLang}: Efficient execution of structured language model programs.
\newblock In \emph{Advances in Neural Information Processing Systems (NeurIPS)}, 2024.
\newblock arXiv:2312.07104.

\end{thebibliography}
